\documentclass[10pt,twocolumn,letterpaper]{article}

\usepackage[pagenumbers]{cvpr}

\usepackage{microtype}

\renewcommand{\paragraph}[1]{\vspace{.5em}\noindent\textbf{#1}}

\DeclareMathOperator*{\argmax}{arg\,max}

\usepackage{xspace}
\usepackage{multirow}

\newcommand{\esd}{ImageNet-ES Diverse\xspace}
\newcommand{\inc}{ImageNet-C\xspace}
\newcommand{\pp}{\,pp\xspace}
\newcommand{\ours}{CAPTA\xspace}
\newcommand{\oracles}{Oracle-S\xspace}
\newcommand{\aepol}{AE\xspace}

\definecolor{cvprblue}{rgb}{0.21,0.49,0.74}
\usepackage[pagebackref,breaklinks,colorlinks,allcolors=cvprblue]{hyperref}

\title{Choosing What to Adapt to: Camera Control for Test-Time Adaptation}

\author{Hongjun Suh$^{1}$ \qquad Young D. Kwon$^{2,3}$ \qquad Hyung-Sin Kim$^{1\dagger}$\\[0.4em]
$^{1}$Graduate School of Data Science, Seoul National University, South Korea\\
$^{2}$Samsung AI Center-Cambridge, UK \qquad $^{3}$University of Cambridge, UK\\
{\tt\small hjsuh319@snu.ac.kr \quad yd.kwon@samsung.com \quad hyungkim@snu.ac.kr}\\[0.2em]
{\small $^{\dagger}$Corresponding author}}

\begin{document}
\maketitle

\begin{abstract}
When a model adapts at test time, the camera setting used to capture each scene affects both its prediction and the data available for subsequent updates. Camera control usually selects captures for a fixed model, but the setting at which the frozen (non-adapted) model is most accurate can be the wrong one to hold during adaptation.
On physical recaptures of the same scenes at 27 settings, another setting is at least one percentage point more accurate during adaptation in 18\% of 720 combinations of model, corruption, and lighting environment, by 4.0 percentage points (\pp) on average.
We introduce \ours, a label-free policy that takes one capture per scene.
\ours{} searches the camera settings using the frozen model's prediction confidence and the pixel entropy of the image, commits to one setting, and then starts adaptation on the resulting stream.
Across four models on ImageNet-ES Diverse, \ours{} improves full-stream accuracy by 16.7\pp over auto-exposure and by 6.6\pp over Lens, which selects among 27 captures of every scene, each followed by the same adaptation.
We also study a probe that compares the leading settings on further batches before the commit. On BatchNorm models, scoring these settings by the prediction entropy that remains after the normalization statistics are replaced, without updating weights, halves the regret of the committed setting, whereas scores from the frozen model do not.
Over a 10,000-prediction stream, committing directly after the search yields higher accuracy on every model, so we report the probe as an option.
\end{abstract}

\section{Introduction}
\label{sec:intro}

\begin{figure}[t]
  \centering
  \includegraphics[width=0.9\linewidth]{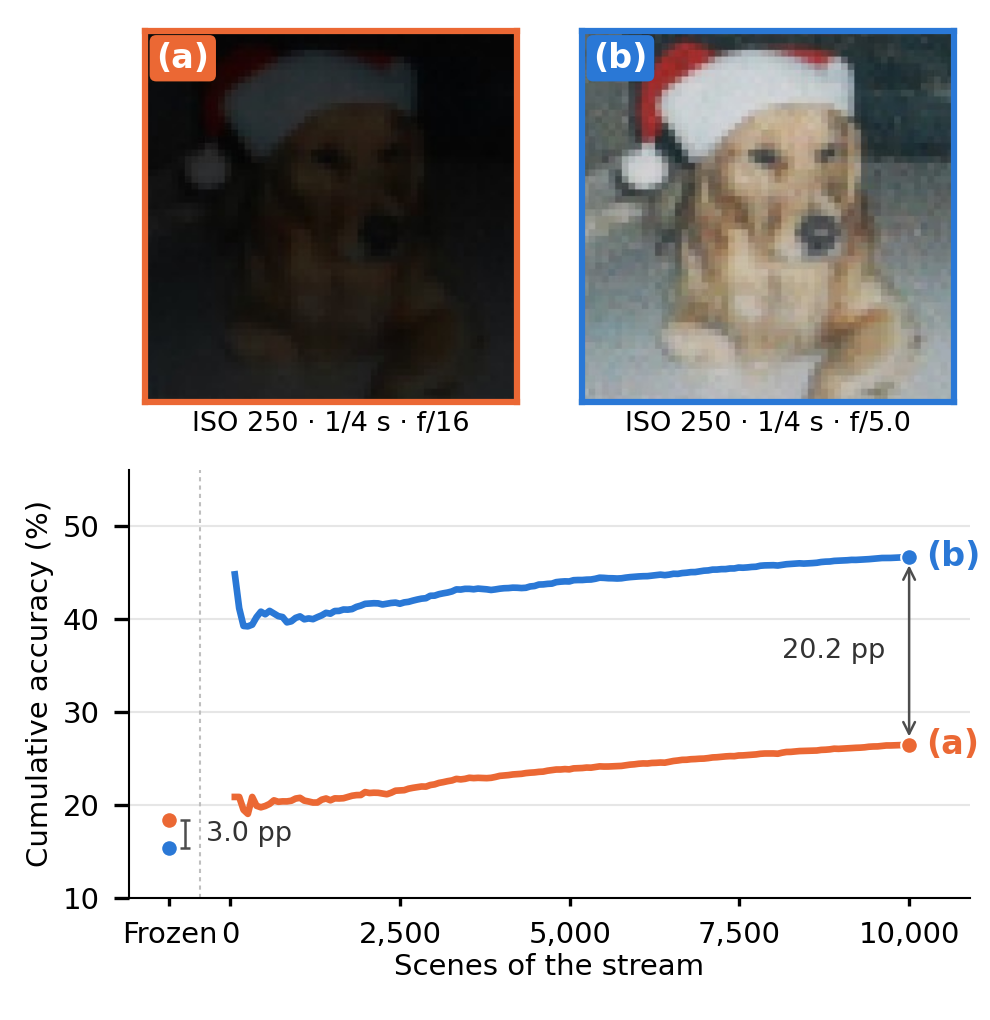}
  \vspace{-3ex}
  \caption{
  \textbf{Opening the aperture reverses which stream a ResNet-50 recognizes best.} Top: one scene under pixelation (severity 5) at two apertures. Bottom: cumulative accuracy of the two streams when a copy of the model adapts to each with TENT; the markers at the left give the frozen model's accuracy. Setting (a) leads by 3.0\pp frozen, whereas setting (b) leads by 20.2\pp with adaptation.
  }
  \vspace{-2ex}
  \label{fig:case}
\end{figure}

A camera chooses the images a model must classify. When the model adapts at test time, the camera also \textit{chooses the images it will learn from}.
Figure~\ref{fig:case} shows why that distinction is important. Under severe pixelation in one lighting environment, opening the aperture from f/16 to f/5 lowers a frozen (non-adapted) ResNet-50's accuracy by 3.0 percentage points (pp). However, when two copies of the same pretrained model adapt separately to the two aperture streams using TENT~\cite{wang2021tent}, f/5 leads by 20.2\pp in stream accuracy.
A policy that maximizes frozen accuracy (i.e., accuracy before adaptation) would choose the worse aperture for adaptation even if it knew both frozen accuracies exactly.

Prior work has learned exposure control jointly with a detector~\cite{onzon2021neuralae}, selected a physical capture for the current scene using model confidence~\cite{baek2025lens}, and combined predictions from several exposures of the same scene~\cite{im2025measurement}. An active tracker can also adapt as it steers a camera~\cite{sun2026stabilizing}.
We investigate a different acquisition problem: \textbf{which fixed camera setting should supply the test-time stream on which a model adapts?} We study streams with stable lighting and changing scene content. Offline, matched recaptures let us evaluate each setting on the same sequence of scenes, starting adaptation from identical pretrained weights.
At deployment, however, the camera chooses a setting \textit{before} capturing each arriving scene and observes only the resulting unlabeled image, and every prediction made while comparing settings counts toward stream accuracy.

Exposure changes how much adaptation helps and, in some cases, which setting wins. On ResNet-50, averaged over clean and corrupted captures in six lighting environments, TENT improves on frozen accuracy by 4.2\pp on auto-exposed streams and by 9.1\pp on streams captured at the setting with the highest frozen accuracy (the \emph{frozen-best setting}). Across four models, another measured setting overtakes the frozen-best setting by at least 1\pp in 126 of 720 combinations of model, corruption, and lighting environment (18\%), by 4.0\pp on average and up to 28\pp. In the other combinations the frozen-best setting ends within 1\pp of the best measured setting, so frozen predictions are a useful guide to the setting but not a sufficient one. We therefore ask how well a camera can narrow the search without labels, and whether it is worth delaying adaptation to check its leading choice.

We introduce \textbf{\ours{}} (CAPture for Test-time Adaptation), a label-free policy that uses a short search to choose a setting for the rest of the stream.
After a per-lighting luminance calibration, \ours{} spends the first 192 arriving scenes, about 2\% of the stream, searching over ISO, shutter speed, and aperture using the frozen model's prediction confidence and the pixel entropy of the image (the entropy of its intensity histogram).
On ResNet-50, the setting with the highest accuracy under TENT is among the five highest-ranked settings (the shortlist) in 86\% of runs and ranks first in 59\%. By default, \ours{} holds that first-ranked setting and starts adaptation from the pretrained weights.

We also study whether probing the shortlist improves this choice.
TENT normalizes incoming BatchNorm activations using current-batch statistics~\cite{schneider2020bnadapt,wang2021tent}.
On our two BatchNorm ResNets, we find that ranking settings offline by accuracy after this test-time normalization alone often identifies the setting preferred by full TENT, consistent with reports that re-estimating the statistics alone substantially improves accuracy under corruption~\cite{schneider2020bnadapt,nado2020predictionbn} and with methods that update the statistics separately from the parameters~\cite{ma2025ondemand,xiao2026efficient}.
The optional probe therefore favors the setting with lower mean prediction entropy after each candidate batch is normalized with its own statistics, and uses this score to rank the streams on which TENT would subsequently adapt. The weights stay fixed and no normalization state carries across candidates, but each extra batch delays persistent updates.

Our contributions are threefold:
\begin{itemize}
    \item    \textbf{Exposure changes the benefit of adaptation and can reverse the preferred setting.}
    Using physical recaptures of the same scenes, we measure how much the same model gains from adaptation at different exposures and how often a setting with lower frozen accuracy overtakes the frozen-best setting.

    \item   \textbf{\ours{} selects a stream for adaptation with one capture per scene.}
    Across four models, clean recaptures, and 30 corrupted variants of ImageNet-ES Diverse~\cite{baek2025lens}, \ours{} is 16.7\pp above auto-exposure and 6.6\pp above Lens with 27 captures per scene, each followed by the same adaptation.

    \item     \textbf{Probing can improve the selected setting while lowering mean stream accuracy.}
    Relative to committing immediately after the same search, the BatchNorm probe roughly halves the mean accuracy lost to choosing a suboptimal setting on both ResNets. Immediate commitment nevertheless gives 0.5\pp higher stream accuracy on ResNet-18 and 0.7\pp higher on ResNet-50 over ten passes through 1,000 scenes.
\end{itemize}

\noindent More broadly, the results suggest that camera control for an adaptive model should be evaluated by the stream it produces for adaptation, and not only by the accuracy of individual captures.

\section{Related Work}
\label{sec:related}

\paragraph{Camera control for recognition.}
Camera settings can be chosen for a vision algorithm rather than for a human viewer~\cite{shim2014autoexposure}.
Exposure controllers for robot vision score a capture by image statistics, such as an entropy-weighted gradient~\cite{kim2018exposure} or a combination of gradient, entropy, and noise~\cite{shin2019camera}, and search the exposure time or gain online.
Neural auto-exposure learns an exposure controller jointly with a detector~\cite{onzon2021neuralae}, and exposure has been learned with reinforcement learning~\cite{lee2024exposurerl,zhang2025exposurevo}.
A parallel line controls the image signal processor instead of the capture, for each image and from the response of the recognition model~\cite{yoshimura2023dynamicisp}.
ImageNet-ES~\cite{baek2024imagenetes} showed that sensor and lighting variation is a shift distinct from digital perturbations. At deployment, Lens~\cite{baek2025lens} selects a capture for the current scene with a model-specific confidence score, ATI~\cite{choi2026ati} makes the sensor the first stage of the pipeline, and measurement plasticity~\cite{im2025measurement} combines predictions from several physical captures of one scene.
Active tracking also couples sensing and adaptation: the model adapts as it steers a camera to follow a target~\cite{sun2026stabilizing}.
We study a different decision: which setting the camera should hold across successive scenes while the model adapts to the stream that this setting supplies.
\ours borrows its search rule from OSUB~\cite{combes2014unimodal}, an algorithm for unimodal bandits~\cite{yu2011unimodal}, and its optional probe from racing~\cite{maron1994racing,evendar2006action}.

\paragraph{Test-time adaptation and label-free performance signals.}
Test-time normalization replaces source activation statistics with statistics estimated from target images~\cite{schneider2020bnadapt,nado2020predictionbn,benz2021revisiting}.
TENT~\cite{wang2021tent} additionally updates normalization parameters by minimizing prediction entropy, SAR~\cite{niu2023sar} adds reliability filtering and sharpness-aware updates for batch-agnostic layers, and SPA~\cite{niu2025spa} uses consistency between an image and a deteriorated view.
Entropy has limits as a signal: it is an unreliable confidence measure under spurious correlations~\cite{lee2024entropy}, and its minimization fails after many adaptation steps~\cite{press2024entropy}.
Long streams motivate resets and anti-forgetting schemes~\cite{wang2022cotta,press2023rdumb,hoang2024petta}, and the evaluation protocol has been questioned for its model selection~\cite{zhao2023pitfalls} and its compute budget~\cite{alfarra2024timeconstraints}, and the methods have been compared again under common settings~\cite{yu2023benchmarkingtta}.
Several methods choose which test samples to adapt on, by skipping unreliable or redundant samples~\cite{niu2022eata} or samples outside the task~\cite{gong2023sotta}. All of these take the images as given.
A related problem is to estimate how well adaptation is working: AETTA uses prediction disagreement to estimate an adapting model's accuracy without labels~\cite{lee2024aetta}, and the selection of TTA hyperparameters without target labels has also been studied~\cite{kim2024tta}.
A camera policy instead needs a relative comparison across candidate streams before it commits to one, which our optional probe provides on BatchNorm models (\cref{sec:probe}).

\paragraph{Evaluating acquisition during adaptation.}
ImageNet-ES and \esd provide physical captures of the same scenes across camera settings and lighting environments~\cite{baek2024imagenetes,baek2025lens}, and sES simulates sensor and environment shift from real recaptures~\cite{kim2026imagenetses}.
These captures let us measure offline what would happen if a model adapted to each setting from the first scene.
Auto-exposure algorithms have likewise been benchmarked offline, on exposure times emulated from bracketed captures, because online comparisons are not reproducible~\cite{gamache2024exposing}. Replaying a policy on recorded captures is in the spirit of replay evaluation for bandits~\cite{li2011unbiased}, but here every setting of every scene is recorded, so no logged round is discarded.
Online, however, the camera sees only its chosen capture for each scene.
\Cref{sec:setting} therefore distinguishes two quantities: the accuracy a fixed setting supports when used from the start, and the accuracy a policy delivers while finding and using that setting.

\section{Problem Setting}
\label{sec:setting}

\paragraph{Problem formulation.}
Scenes $s_1, s_2, \dots, s_T$ arrive one at a time.
For each scene, a capture policy $\pi$ chooses a camera sensor setting $a_t \in \mathcal{A}$ before the capture and the camera returns one image $x_t = \mathrm{capture}(s_t, a_t)$.
Here $\mathcal{A}$ is the $3\times3\times3$ grid of (ISO, shutter speed, aperture) of \esd~\cite{baek2025lens}, 27 settings, plus auto-exposure.
A classifier $f_\theta$ predicts $\hat y_t = f_{\theta_t}(x_t)$, and an adaptation operator updates its parameters online without labels, $\theta_{t+1} = A(\theta_t, x_t)$, in batches of $B = 64$.
The quantity of interest is the \emph{stream accuracy}, the fraction of the $T = 10{,}000$ predictions that are correct, which includes every image captured during the search.

\paragraph{Dataset.}
We use the \esd~\cite{baek2025lens} test split: 1,000 scenes (ILSVRC-2012 validation images of the 200 Tiny-ImageNet classes, printed and re-photographed with a physical camera) $\times$ 27 settings $\times$ six lighting environments (\emph{lightings}; l1--l4, l6, l7), plus auto-exposed shots.
Corrupted \esd applies the 15 \inc corruptions~\cite{hendrycks2019imagenetc} to every image after it is captured, so the corruption's effect depends on the exposure it meets (severities 3 and 5; \cref{supp:protocol} of the supplementary material).
A \emph{cell} is a (model, condition, lighting environment) triple, a \textit{condition} being clean capture or one corruption at one severity.

\paragraph{Models and TTA.}
We employ ResNet-18 and ResNet-50 (BatchNorm)~\cite{he2016resnet}, ResNet-50 with GroupNorm~\cite{wu2018gn} (\emph{GroupNorm} for short), and ViT-B/16 (LayerNorm; \emph{ViT} for short)~\cite{dosovitskiy2021vit}.
Each model is adapted by a test-time adaptation (TTA) method suited to its normalization layer, TENT~\cite{wang2021tent} on BatchNorm and SPA~\cite{niu2025spa} on GroupNorm and LayerNorm, with the official configurations and one gradient step per batch.
Predictions and the scores a policy uses are taken in the 200-class label space of the dataset (\cref{supp:protocol}).
Test-time normalization~\cite{schneider2020bnadapt,nado2020predictionbn}, which replaces the source BatchNorm statistics with those of the batch and updates no weights, serves as a diagnostic on BatchNorm. Applied to one batch of a candidate setting, we call it \emph{statistics repair}.

\paragraph{Reference policies.}
A deployed camera takes one capture per scene, as do auto-exposure and \ours.
Policies that need all 27 captures of a scene serve as references.
\emph{\aepol}: the camera's auto-exposure (one of the scene's auto-exposed shots, drawn at random).
\emph{Lens}: the capture with the highest model confidence among the 27 of each scene~\cite{baek2025lens}; the frozen model scores the captures and the adapting model predicts.
\emph{\oracles}: for each scene, a capture that the model classifies correctly if one exists, which needs labels and all 27 captures (named as in~\cite{baek2025lens}).
\emph{Frozen-best setting}: the setting with the highest \emph{frozen} accuracy in a cell.
\emph{TTA-best setting}: the measured setting with the highest stream accuracy when the same TTA method, with the same seed, starts at the first scene and holds that setting, found post hoc with labels (\cref{supp:census}).
As references, both settings are held for the whole stream with TTA.
The TTA-best setting is a reference for policies that hold one setting, not a ceiling: a policy that searches first serves its early predictions differently and enters another adaptation trajectory, and in some runs it ends above the reference.
We compare \ours with it to separate the value of the chosen setting from the accuracy delivered while finding and using it.

\paragraph{Streams and metrics.}
A stream is ten passes over the 1,000 scenes of one lighting environment, 10,000 images in total (\cref{sec:setup} gives the reason).
Besides the stream accuracy, we report the \emph{late window} (passes 8--10), a secondary, descriptive measure defined after the main campaign, which shows where the stream has settled.
For a setting $a$, its \emph{fixed-stream accuracy} is the stream accuracy of the policy that holds $a$ from the first scene.

\section{Analysis: Camera Settings under Test-Time Adaptation}
\label{sec:study}

We first analyze how camera settings and test-time adaptation interact, with the models and TTA methods of \cref{sec:setting}.
Four observations motivate the design of \ours.

\subsection{The Best Setting Changes with Adaptation}
\label{sec:overtake}

A natural choice for the setting to hold is the one with the highest frozen accuracy.
We test this choice in every corrupted cell (protocol in \cref{supp:census}).
A cell shows a \emph{ranking reversal} when the TTA-best setting is not the frozen-best setting and ends at least 1\pp above it.
A setting other than the frozen-best setting wins in 18\% of the cells, by up to 28\pp, and 96\% of these margins exceed twice their seed standard error.
We ran all 27 settings in two lightings and the five with the highest frozen accuracy in the other four.
A setting that wins on two seeds also wins on the held-out third seed in 97\% of cases.
On BatchNorm its held-out margin equals the in-sample one, while on GroupNorm and ViT it shrinks to about a point.
On clean captures a ranking reversal almost never occurs: adaptation rarely reorders the top settings there, and ranking reversals appear when a corruption adds a shift that adaptation removes by different amounts at different settings.
Ranking reversals of 3\pp or more concentrate in zoom blur, pixelate, snow, motion blur, elastic deformation, and contrast.
Choosing by frozen accuracy can thus fail by a large margin in identifiable conditions, but it remains an informative starting point: averaged over the grid, the labeled frozen-best setting ends within a point of the TTA-best setting (\cref{sec:results}).

\paragraph{Mechanism.}
On the two BatchNorm ResNets, statistics repair alone reproduces most of TENT's ranking reversals. On GroupNorm and LayerNorm the reversals depend on the adaptation method (\cref{supp:census}).
In the BatchNorm cells with a ranking reversal, the TTA-best setting has \emph{lower} frozen accuracy than the frozen-best setting by definition but a larger gain from statistics repair alone in nearly every case, and the reversal margin correlates 0.91 with the difference in repair gain.
Its captures are brighter, clip fewer pixels to black, and have higher pixel entropy.
Its gain is not explained by a larger distance from the source statistics: in the early layers its batch statistics are \emph{closer} to the source, and that distance ranks the settings poorly (\cref{supp:sensitivity}).
The selection signal should therefore not rely on the frozen model's predictions alone, and two label-free quantities carry part of what it misses.
One is the image itself: the pixel entropy of the capture is higher at the TTA-best setting.
The other exists on BatchNorm only: the prediction entropy after statistics repair picks the TTA-best setting more often than labeled frozen accuracy does (78\% \vs 68\%; \cref{sec:ablation}).

\subsection{Camera Sensor Control and Adaptation Are Complementary}
\label{sec:split}

\begin{figure}[t]
  \centering
  \includegraphics[width=\linewidth]{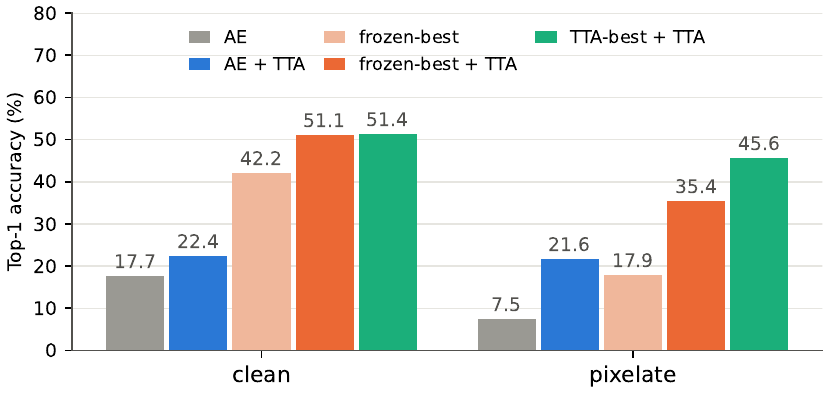}
  \caption{\textbf{Camera sensor control and adaptation, separately and together} (ResNet-50 with TENT, mean over the six lightings; pixelate at severity 5).
  Frozen-best and TTA-best = the setting with the highest frozen accuracy and the highest accuracy with TTA in each lighting.
  Under pixelation, TTA gains more at the frozen-best setting than under auto-exposure, and choosing the setting for the adapted model adds another 10\pp.}
  \label{fig:levers}
\end{figure}

\Cref{fig:levers} compares camera sensor control and adaptation, applied separately and together.
In most cells, moving to the frozen-best setting without adapting gains more than adapting on the auto-exposed stream, whereas adaptation gains more under noise, elastic deformation, and snow on the ResNets, where the frozen model is close to zero accuracy at every setting.
The two are complementary in two ways, which \cref{fig:levers} separates.
First, adaptation gains more at the frozen-best setting than on the auto-exposed stream, in most cells of every model (\cref{supp:levers}).
Second, the setting can be chosen for the adapted model, which adds another 10\pp under pixelation.
A labeled oracle for the normalization parameters shows the limit of adaptation alone (\cref{supp:levers}): even with labels, fitting these parameters recovers only a quarter to a half of the accuracy that auto-exposed captures lose relative to the original images.
We therefore choose the setting first and adapt afterward.

\subsection{Per-Scene Selection under Adaptation}
\label{sec:compat}

\begin{table}[t]
  \centering\small
  \caption{\textbf{Capture policies with and without TTA under corruption} (accuracy in \%; severity 5, lightings l1 and l7).
  Captures = exposures of each scene that the policy needs.
  Lens and \oracles choose a capture for every scene, whereas the frozen-best and TTA-best rows and \ours hold one setting.
  The \ours row is discussed in \cref{sec:method}.
  Clean captures, for all four models, are in \cref{supp:compat}.}
  \label{tab:compat}
  \resizebox{\linewidth}{!}{\begin{tabular}{llc cc cc}
    \toprule
    & & & \multicolumn{2}{c}{ResNet-50} & \multicolumn{2}{c}{ViT-B/16} \\
    Policy & Captures & Labels & Frozen & +TTA & Frozen & +TTA \\
    \midrule
    \aepol & 1 & no & 3.6 & 7.2 & 17.6 & 22.3 \\
    Lens & 27 & no & 7.6 & 10.3 & 35.3 & 40.6 \\
    \oracles & 27 & yes & 18.1 & 19.0 & 54.6 & 67.0 \\
    Frozen-best setting & 27 & yes & 9.0 & 16.6 & 39.7 & 53.1 \\
    TTA-best setting & 27 & yes & 8.6 & 18.2 & 39.6 & 53.6 \\
    \ours & 1 & no & 7.9 & 16.4 & 36.5 & 49.1 \\
    \bottomrule
  \end{tabular}}
\end{table}

Prior camera sensor policies re-choose the setting for every scene so that each scene is captured as well as possible for the pretrained model~\cite{baek2025lens,choi2026ati}, without regard to adaptation.
\Cref{tab:compat} adds TTA to them and to fixed settings.

With TTA, Lens, which chooses among 27 captures for every scene, falls below a single setting held for the whole stream, the TTA-best setting, on both models.
On BatchNorm, a setting that changes from scene to scene gains little from adaptation even when the selection is ideal.
With TENT on ResNet-50, \oracles, which uses labels, gains less than a point from adaptation, while the frozen-best and the TTA-best setting each gain more than seven. On clean captures, \oracles performs below its frozen accuracy on the two ResNets (\cref{supp:compat}).
On ViT-B/16 a changing setting does no harm: \oracles gains about as much from SPA as the TTA-best setting and remains well above it, so holding one setting is not superior in general. It is the label-free per-scene selector that does not combine with adaptation.
We therefore hold one setting for the stream: with adaptation, a single setting can outperform Lens, and once it is chosen, holding it takes one capture per scene.

\subsection{The Settings Have One Coarse Peak and Several Local Ones}
\label{sec:structure}

A camera that takes one capture per scene has to find its setting by searching, so the shape of accuracy over the settings matters.
We order the 27 settings by exposure in stops, which is also the order of the mean brightness of their captures.
Along this order, frozen accuracy has a single coarse peak in every cell (\cref{supp:method}): it is near zero at the darkest settings, rises to a narrow range of good settings, and falls again where the image saturates.
Three quarters of the settings stay below half of the best accuracy.
Within the good range the order is irregular: neighboring settings differ by a few points, and three to four settings per cell cannot be improved by changing one exposure parameter although they are not the best.
A climb that always moves to the better neighbor, started at the setting whose brightness matches auto-exposure, therefore ends among the five best settings in 98\% of the cells but within 1\pp of the best one in only 65\%.
We therefore search locally from that start, and we expect the search to find the range of good settings more reliably than the best setting within it.

\section{Method}
\label{sec:method}

\begin{figure*}[t]
  \centering
  \includegraphics[width=\linewidth]{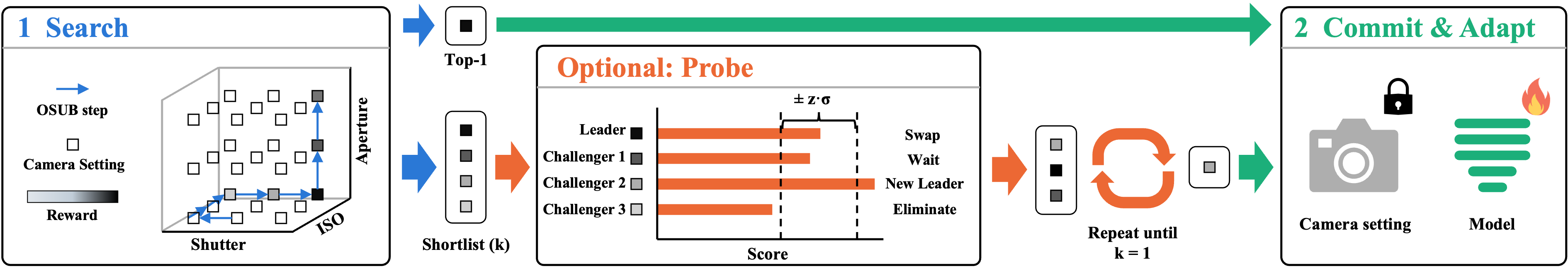}
  \caption{\textbf{\ours on one stream.} Step 1: the frozen model searches the camera settings and selects one. Step 2: the camera commits to it, and adaptation starts on that setting's stream. An optional probe compares the shortlisted settings before the commit.}
  \label{fig:method}
    \vspace{-0.5em}
\end{figure*}

\paragraph{Overview.}
\ours (\cref{fig:method}) has two steps: a search with the frozen model that selects a setting, and a commit followed by adaptation.
The design follows the analysis in \cref{sec:study}: one setting is held for the stream (\cref{sec:compat}), it is chosen before adaptation starts (\cref{sec:split}), the signal that chooses it does not rely on the model's confidence alone (\cref{sec:overtake}), and it is found by a local search over neighboring settings (\cref{sec:structure}).
An optional probe between the two steps spends more images to check the choice (\cref{sec:probe}).
Hyperparameter values are given in \cref{sec:setup}.

\subsection{Step 1: Searching with the Frozen Model}
\label{sec:step1}

Step~1 has to locate the range of good settings within a few hundred captures.
The search images count toward stream accuracy, so the search should also capture well while it explores, which is the objective of a bandit and not of a rule that only identifies the best setting.
Since accuracy has one coarse peak over exposure (\cref{sec:structure}), the search moves between neighboring settings from a start of ordinary brightness, and it does not sample the many dark or saturated settings that a search over all settings would have to try.
Since a single capture gives a noisy reward and neighboring settings differ irregularly, the search averages the rewards of each setting and keeps exploring the neighbors of the current best one, where a greedy climb would stop at the first setting that no neighbor improves.
This is the sampling rule of OSUB~\cite{combes2014unimodal}, an algorithm for unimodal bandits~\cite{yu2011unimodal}.
We prefer it to a search that explores at random because its exploration is directed by a confidence index and it has no exploration rate to set.
Its guarantees assume a reward with no second local maximum, which holds here only coarsely, so we borrow the rule and not the guarantees.

\paragraph{Reward.}
Each capture $x_t$ taken at setting $a_t$ yields a reward $r_t = z(c_t) + w\,z(h_t)$, where $c_t$ is the frozen model's confidence (its maximum softmax probability), $h_t$ the pixel entropy of the image (the entropy of its 256-bin gray histogram), $z(\cdot)$ the z-score over the captures so far, and $w$ a weight.
The two terms are complementary: a capture that clips or saturates loses pixel entropy whatever the model predicts, and the settings at which an adapted model is most accurate are brighter and of higher pixel entropy than the ones the frozen model prefers (\cref{sec:overtake}).
The image term keeps the search away from settings at which the model is confidently wrong (\cref{sec:ablation}).

\paragraph{Search.}
Two settings are neighbors when they differ by one level of one exposure parameter.
The leader is the setting with the highest mean reward. In every $(\gamma + 1)$th round in which a setting leads, the camera plays the leader, and in the other rounds it plays the setting with the highest upper confidence bound among the leader and its neighbors. As in OSUB, $\gamma$ is the largest number of neighbors of a setting, which is six here.
This neighborhood grows linearly with the number of parameters, so the search scales to more settings.
The search starts at the setting whose mean image luminance in the current lighting is nearest to auto-exposure's, a luminance calibration of the camera that needs no labels and no model (\cref{supp:method}).
After $n_1$ scenes the setting with the highest mean reward is the leader $\ell$, and the $k$ settings with the highest mean reward form a shortlist $\mathcal{S}$, ordered by reward, which only the optional probe uses.

\subsection{Step 2: Commit and Adaptation}
\label{sec:step2}
\label{sec:step3}

The camera commits once and holds $\ell$ for the rest of the stream: on BatchNorm a stream whose setting keeps changing gains little from adaptation (\cref{sec:compat}).
Adaptation starts from the frozen parameters, and no update is taken during the search, so every adapted batch comes from one setting.

\paragraph{Cost.}
\ours takes one capture per scene, no labels, and no additional forward pass (\cref{tab:compat}).
Its cost is the \emph{residual} of \cref{sec:gap}: the $n_1$ search images are served by the frozen model at a moving setting, and adaptation starts after them.

\subsection{Optional Step: Probing the Shortlist before the Commit}
\label{sec:probe}

Step~1 finds the range of good settings more reliably than the best setting within it (\cref{sec:structure}), and it ranks the settings with the frozen model only.
On BatchNorm, the analysis of \cref{sec:overtake} offers a score that goes beyond the frozen model, and a probe can use that score to compare the shortlisted settings on batches of consecutive scenes before the commit.

\paragraph{Score.}
A probe batch is $B$ consecutive scenes captured at one shortlisted setting $a$ and scored by
\begin{equation}
  q(a) = -\frac{1}{B}\sum_{x \in \text{batch}} H\!\left(f_{\theta_0^{(\text{batch})}}(x)\right),
  \label{eq:score}
\end{equation}
the negative mean prediction entropy under $\theta_0^{(\text{batch})}$, the frozen parameters after statistics repair on that batch, so that a higher score is better. No statistics are carried from one batch to the next.
The score, which we call the \emph{repair entropy}, is high when little uncertainty is left after the repair that TENT performs first, and the same forward pass serves the predictions of the batch.
On LayerNorm there are no statistics to replace, so a probe can only measure the frozen model's confidence on more images. We evaluate that variant on ViT-B/16, with $q(a)$ the mean confidence of the batch.
We do not recommend the probe on our GroupNorm model, where the frozen confidence does not track accuracy across settings (\cref{sec:ablation}).

\paragraph{Test.}
The probe is a leader--challenger comparison in the style of racing~\cite{maron1994racing,evendar2006action}. Its stopping threshold is empirical, so it does not inherit racing's guarantee of returning the best setting.
Every $m$th batch goes to the current challenger, the rest to the leader, so the stream is served mostly by the leading setting while the probe runs.
A challenger whose mean score is more than $z$ standard errors below the leader's is eliminated, one that is as far above it takes over as leader, and the probe ends when no challenger is left (\cref{supp:method}).
The probe delays the commit by roughly an eighth of our streams. \cref{sec:ablation} examines whether a better setting is worth that delay.

\section{Experiments}
\label{sec:exp}

\subsection{Experimental Setup}
\label{sec:setup}
Data, models, TTA methods, and reference policies are those of \cref{sec:setting}.
The main grid covers clean captures and all corrupted conditions in all six lightings, with three seeds per cell.
We use ten passes because the dataset provides recaptures of 1,000 scenes only, and one pass is too short for SPA, which obtains most of its gain between passes 2 and 6 (\cref{supp:convergence}). Ten passes over 1,000 scenes approximate a stream of 10,000 distinct scenes well enough for our comparisons: when every scene is seen only once, SPA gains as much or more, and \ours keeps its lead over Lens\,+\,TTA (\cref{supp:novel}).
Results are averaged over the seeds of a cell and then over cells. The \emph{gap} is the accuracy of the TTA-best setting minus that of \ours.
The hyperparameters of the search ($n_1 = 192$, $w = 2$, $\gamma = 6$) and of the optional probe ($k = 5$, $m = 2$, $z = 1$) were fixed offline on the recorded captures of l1 and l7 before the campaign and not tuned afterward (\cref{supp:protocol}).
The campaign ran \ours with the probe, and we made the probe optional afterward, on the basis of stream accuracy. The two lightings l1 and l7 alone lead to the same decision (\cref{supp:sensitivity}). All numbers of \ours are from runs without the probe on the same cells and seeds, unless stated otherwise.

\subsection{Main Results}
\label{sec:results}

\begin{figure}[t]
  \centering
  \includegraphics[width=\linewidth]{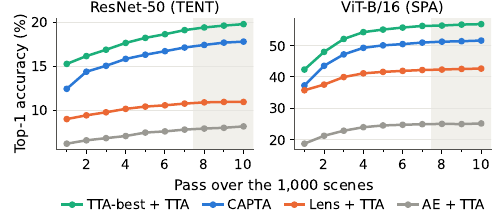}
  \caption{\textbf{Accuracy by pass under corruption} (severity 5, mean over the cells of the main grid). \ours is above Lens\,+\,TTA from the first pass, which includes its search, and then runs parallel to the labeled TTA-best setting. Shaded: the late window.}
  \label{fig:main}
  \vspace{-1.5em}
\end{figure}

\begin{table*}[t]
  \centering\small
  \setlength{\tabcolsep}{3pt}
  \caption{\textbf{Main results on \esd} (stream accuracy in \%, including the search). Every policy is followed by TTA. \aepol = auto-exposure; Frozen-best and TTA-best = these two settings, chosen with labels and held with TTA. Corrupted = 15 corruptions at severities 3 and 5; All cells adds the clean captures. Gap = TTA-best minus \ours (pp) over the full stream and over the late window.}
  \label{tab:main}
  \begin{tabular*}{\textwidth}{@{\extracolsep{\fill}} l cccc cccc ccccc cc @{}}
    \toprule
    & \multicolumn{4}{c}{Clean captures} & \multicolumn{4}{c}{Corrupted captures} & \multicolumn{5}{c}{All cells} & \multicolumn{2}{c}{Gap} \\
    \cmidrule{2-5}\cmidrule{6-9}\cmidrule{10-14}\cmidrule{15-16}
    Model & \aepol & Lens & \textbf{\ours} & \shortstack{TTA-\\best} & \aepol & Lens & \textbf{\ours} & \shortstack{TTA-\\best} & \aepol & Lens & \shortstack{Frozen-\\best} & \textbf{\ours} & \shortstack{TTA-\\best} & Full & Late \\
    \midrule
    ResNet-18 & 19.6 & 39.7 & \textbf{46.2} & 47.0 & 8.3 & 12.5 & \textbf{19.6} & 21.3 & 8.6 & 13.4 & 21.2 & \textbf{20.5} & 22.1 & 1.62 & 1.53 \\
    ResNet-50 & 22.4 & 45.4 & \textbf{50.6} & 51.4 & 9.3 & 14.9 & \textbf{22.0} & 24.1 & 9.7 & 15.9 & 23.7 & \textbf{23.0} & 25.0 & 2.03 & 1.99 \\
    ResNet-50-GN & 33.7 & 53.1 & \textbf{59.2} & 59.8 & 11.5 & 22.7 & \textbf{27.7} & 30.6 & 12.2 & 23.7 & 31.2 & \textbf{28.7} & 31.5 & 2.78 & 2.81 \\
    ViT-B/16 & 62.5 & 75.2 & \textbf{80.9} & 81.4 & 32.2 & 50.4 & \textbf{57.6} & 61.3 & 33.2 & 51.2 & 61.6 & \textbf{58.3} & 62.0 & 3.63 & 3.51 \\
    \midrule
    All models & 34.5 & 53.3 & \textbf{59.2} & 59.9 & 15.3 & 25.1 & \textbf{31.7} & 34.3 & 15.9 & 26.0 & 34.4 & \textbf{32.6} & 35.1 & 2.52 & 2.46 \\
    \bottomrule
  \end{tabular*}
\end{table*}

\Cref{tab:main} gives the main results for the four models over the whole grid, and \cref{fig:main} the accuracy by pass under corruption for ResNet-50 and ViT-B/16. Results per corruption and per severity are in \cref{supp:percorr}.
\ours reaches 32.6\% stream accuracy: 16.7\pp above auto-exposure\,+\,TTA (15.9\%), 6.6\pp above Lens\,+\,TTA with 27 captures per scene (26.0\%), and 2.5\pp below the labeled TTA-best setting on the full stream, with nearly the same gap in the late window.
The standard error over seeds of each of these differences is about 0.2\pp.
On clean captures, where adaptation rarely changes the best setting, \ours is 5.9\pp above Lens\,+\,TTA and less than a point below the TTA-best setting (clean columns of \cref{tab:main}), so the gain over Lens\,+\,TTA does not depend on adaptation changing the best setting.
Where adaptation does change it, \ours ends above the labeled frozen-best setting: in the cells with a ranking reversal it is 2.1\pp above it on average and above it in four cells out of five (\cref{supp:census}). Under pixelation at severity 5, for example, a ResNet-50 with TENT reaches 35.4\% at the frozen-best setting, 44.1\% with \ours, and 45.6\% at the TTA-best setting.
In the other cells the frozen-best setting is the TTA-best setting or within a point of it, and \ours ends 2.7\pp below it. Over the whole grid, the labeled frozen-best setting with TTA is therefore within 0.7\pp of the TTA-best setting, and \ours, without labels, ends within two points of the frozen-best setting.
The gap to the TTA-best setting is smaller on the two BatchNorm models than on GroupNorm and ViT, and it varies by up to 2.4\pp across the lightings (\cref{supp:protocol}).
At severity 5, \ours is above Lens\,+\,TTA under every corruption on ResNet-50 and ViT and under all but one on the other two models, and its largest gaps to the TTA-best setting occur under snow (\cref{supp:percorr,sec:gap}).

\paragraph{Further evaluations.}
On the original ImageNet-ES~\cite{baek2024imagenetes}, with 1,000 other scenes under 64 settings, \ours unchanged is above auto-exposure\,+\,TTA and Lens\,+\,TTA in every cell and within two points of the TTA-best setting (\cref{supp:es64}).
In runs with TENT and with SAR~\cite{niu2023sar} on GroupNorm and ViT, which include the optional probe, \ours ends two to three points below the TTA-best setting of each method (\cref{supp:offlabel}).
On 9,000 unseen scenes with simulated captures~\cite{kim2026imagenetses} under fog, snow, and frost, \ours is above Lens\,+\,TTA for every model, by 7.9\pp on average (\cref{supp:novel}).

\subsection{Analysis of the Remaining Gap}
\label{sec:gap}

The gap of a run to the TTA-best setting splits into two terms. The \emph{selection regret} (regret for short) is the fixed-stream accuracy of the TTA-best setting minus that of the committed setting, that is, what a better setting would have gained. The \emph{residual} is the committed setting's fixed-stream accuracy minus the accuracy of \ours, the cost of the search images and of the later start of adaptation.
For \ours the residual is a fraction of a point on every model and is gone in the late window (\cref{supp:gapfail}).
The gap is therefore almost entirely selection regret: \ours commits to the TTA-best setting in about six runs out of ten (its \emph{hit rate}), and in the others its setting is a few points worse.

\paragraph{Failure cases.}
Three groups of runs account for most of the large gaps (\cref{supp:gapfail}).
(a) \emph{Frost and snow}: the TTA-best setting is among the longest exposures, which the reward ranks low, so the search rarely selects it.
(b) \emph{GroupNorm cells with near-zero frozen accuracy}: under heavy noise, snow, fog, and elastic deformation the frozen model is below 10\% at every setting, so its confidence cannot rank the settings, although SPA still gains at the TTA-best setting.
(c) \emph{SPA collapse on ViT}: under the harshest corruptions SPA collapses to near-zero accuracy in some runs, depending on the first batches it adapts on, so a run of \ours can show a large gap even when it commits to the TTA-best setting.
Outside these three groups the gap is 1.4\pp.

\subsection{Ablation Study}
\label{sec:ablation}
The full tables are in \cref{supp:sensitivity}. Variants without a measured run are evaluated by replay, which joins the logged search of a variant to the measured fixed stream of the setting it commits to and reproduces the mean accuracy of the measured runs of \ours to within 0.03\pp (\cref{supp:splice}).

\begin{table}[t]
  \centering\small
  \setlength{\tabcolsep}{3pt}
  \caption{\textbf{\ours without (--) and with (+p) the optional probe} (main grid, three seeds). Acc.\ = stream accuracy (\%); Late = accuracy over passes 8--10; Hit = share of runs that commit to the TTA-best setting (\%); Regret = fixed-stream accuracy of the TTA-best setting minus that of the committed setting (pp); $\geq$5 = share of runs that end 5\pp or more below the TTA-best setting (\%). The probe scores the repair entropy on BatchNorm and the frozen confidence on GroupNorm and ViT. }
  \label{tab:probe}
  \resizebox{\linewidth}{!}{\begin{tabular}{l cc cc cc cc cc}
    \toprule
    & \multicolumn{2}{c}{Acc.} & \multicolumn{2}{c}{Late} & \multicolumn{2}{c}{Hit} & \multicolumn{2}{c}{Regret} & \multicolumn{2}{c}{$\geq$5} \\
    \cmidrule(lr){2-3}\cmidrule(lr){4-5}\cmidrule(lr){6-7}\cmidrule(lr){8-9}\cmidrule(lr){10-11}
    Model & -- & +p & -- & +p & -- & +p & -- & +p & -- & +p \\
    \midrule
    ResNet-18 & 20.5 & 20.0 & 21.9 & 22.2 & 60 & 72 & 1.40 & 0.76 & 11 & 7 \\
    ResNet-50 & 23.0 & 22.3 & 25.2 & 25.5 & 59 & 73 & 1.78 & 0.94 & 15 & 11 \\
    ResNet-50-GN & 28.7 & 26.5 & 30.6 & 29.7 & 53 & 58 & 2.60 & 3.13 & 22 & 32 \\
    ViT-B/16 & 58.3 & 56.3 & 61.2 & 62.4 & 61 & 75 & 3.29 & 1.65 & 18 & 30 \\
    \midrule
    All models & 32.6 & 31.3 & 34.7 & 34.9 & 58 & 70 & 2.27 & 1.62 & 17 & 20 \\
    \bottomrule
  \end{tabular}}
    \vspace{-0.5em}
\end{table}

\paragraph{Effect of the optional probe.}
\Cref{tab:probe} compares \ours with the variant that runs the optional probe of \cref{sec:probe} after the same search.
The probe improves the committed setting on three of the four models: on the ResNets and on ViT it raises the hit rate by more than ten points and roughly halves the regret. On GroupNorm, the regret rises instead, because the frozen confidence does not track accuracy across settings on this model.
The probe lowers stream accuracy on every model and in every seed, because the images before the commit are served without adaptation.
The cost is half a point on the ResNets with TENT and two points on GroupNorm and ViT with SPA, and it is larger on unseen scenes.
In the late window the probe is slightly ahead on the ResNets and about a point ahead on ViT. We did not measure a stream long enough for the probe to produce higher stream accuracy.
The share of runs that end 5\pp or more below the TTA-best setting falls with the probe on the ResNets and rises on GroupNorm and ViT, on ViT because adaptation starts later and not because of the choice. On ResNet-50, for example, the probe costs 0.7\pp of stream accuracy but lowers the share of runs that end 10\pp or more below the TTA-best setting from 2.9 to 0.5\%.
Stream accuracy is our main metric, so we leave the probe out of \ours and report it as an option on BatchNorm and ViT for deployments in which a better setting matters more than early accuracy.

\paragraph{Probe score.}
On BatchNorm, the improvement comes from the repair and not from the additional images: the same probe scored by the frozen model's prediction entropy or confidence leaves the regret unchanged. In an offline ranking of all 27 settings, the repair entropy also selects the TTA-best setting more often than three alternatives do: the frozen model's prediction entropy, labeled frozen accuracy, and the distance of the batch statistics from the source statistics. On ViT, the probe helps because it averages an already good signal over more images.

\paragraph{Search reward.}
The pixel-entropy term of the reward helps on every model. Compared with a search on confidence alone, it raises the hit rate by more than ten points, including in the cells with a ranking reversal, lowers the regret, and halves the accuracy lost during the search. Under Gaussian and impulse noise, a confidence-only search favors settings at which the model is confidently wrong. The lead over Lens\,+\,TTA does not depend on this term: the confidence-only search is about 5\pp above it on the full stream. Holding the luminance-calibrated start setting from the first scene ends 5 to 9\pp below \ours, so the calibration alone does not explain the result. On every model, TTA gains more on the stream \ours selects than on the auto-exposed stream.

\paragraph{Other variations.}
Alternative image statistics in the reward, prediction entropy in place of confidence, joint and exposure-aware moves, the search length, and the probe thresholds are varied in \cref{supp:sensitivity,supp:confent}, and none changes the conclusions.

\section{Conclusion}
\label{sec:discussion}
\label{sec:conclusion}
The frozen-best setting can be the wrong one to hold when the model adapts to its stream.
\ours takes one capture per scene, searches the camera settings with the frozen model's confidence and the pixel entropy of the image, commits to one setting, and then starts adaptation on its stream. On \esd, with the same TTA method, it ends above auto-exposure and above Lens with 27 captures per scene, and a few points below a labeled reference.
On BatchNorm, prediction entropy after a label-free statistics repair identifies better settings than scores from the frozen model do.
Probing the shortlist with it reduces large errors in the committed setting, but committing directly after the search gives higher accuracy over our 10,000-prediction streams, so the probe is an option and not part of the method.

\paragraph{Limitations.}
The main benchmark is one dataset from one camera rig, with classification, stable lighting, and streams that replay 1,000 recaptured scenes ten times.
Its corruptions are digital and applied after capture, so exposure-dependent corruptions such as fog or snow are modeled only approximately.
A second dataset with 64 settings and a simulation of unseen scenes are controls for these limits, not replacements (\cref{supp:es64,supp:novel}).
The search starts from a luminance calibration measured on the recorded captures of each lighting.
A label-free signal for batch-agnostic layers that goes beyond the frozen model, and detecting when a change of lighting warrants a new search, remain open.

\section*{LLM Usage Statement}
We used LLM assistants (Claude and ChatGPT) in preparing this paper. In writing, they checked grammar, wording, and the consistency of terminology and numbers against our result files; all technical content, claims and conclusions were written by the authors, who reviewed and edited every passage. They helped write experimental code (data loading for ImageNet-ES Diverse, the scripts that run the test-time adaptation streams across the evaluation grid, the offline replays of the search and probe, and the scripts that aggregate results into tables and figures); the authors specified, reviewed and tested this code.

{
    \small
    \bibliographystyle{ieeenat_fullname}
    \bibliography{main}
}

\clearpage

\clearpage
\maketitlesupplementary

\appendix
\providecommand{\fitwidth}[1]{\resizebox{\ifdim\width>\linewidth\linewidth\else\width\fi}{!}{#1}}
\renewcommand{\topfraction}{0.9}\renewcommand{\dbltopfraction}{0.9}\renewcommand{\textfraction}{0.08}
\renewcommand{\floatpagefraction}{0.8}\renewcommand{\dblfloatpagefraction}{0.8}\setcounter{topnumber}{3}\setcounter{dbltopnumber}{3}\setcounter{totalnumber}{5}

\noindent This supplement follows the order of the main paper. \Cref{supp:protocol,supp:method} give the protocol and the method in full. \Cref{supp:census,supp:levers,supp:compat} support the analysis of \cref{sec:study}. \Cref{supp:percorr,supp:es64,supp:novel,supp:offlabel,supp:gapfail} extend the results of \cref{sec:results,sec:gap}, and \cref{supp:sensitivity,supp:confent} extend the ablations of \cref{sec:ablation}. \Cref{supp:convergence,supp:splice} document the ten-pass streams and the replay that some ablations use. Numbered sections, \cref{fig:case,fig:levers,fig:method,fig:main}, \cref{tab:compat,tab:main,tab:probe}, and all citations refer to the main paper and its reference list.

\section{Protocol Details}
\label{supp:protocol}

\paragraph{Dataset and camera settings.}
\esd~\cite{baek2025lens} provides, for each of 1,000 scenes and six lighting environments, one capture at each of 27 manual settings and five auto-exposed shots. The 27 settings are the full grid of three ISO values (250, 2,000, and 16,000), three shutter times (1/4, 1/60, and 1/1000\,s), and three apertures (f/5, f/9, and f/16). The scenes are printed images that are photographed again with the camera, so every setting of a scene shows the same content.

\paragraph{Streams.}
A stream consists of ten passes over the 1,000 scenes of one lighting environment. Each pass is a new random permutation of the scenes, and the seed fixes the permutations and the randomness of the TTA method.
The images arrive in batches of 64 with one adaptation step per batch, which gives 156 steps per stream.
Accuracy is recorded per image, so the accuracies of a pass and of a window are exact.
The predictions of a batch are issued once its 64 scenes have arrived, and the model that serves the predictions is the one that adapts.

\paragraph{Models.}
ResNet-18 and ResNet-50 are the torchvision \texttt{IMAGENET1K\_V1} checkpoints, with resizing to 256 pixels, a center crop of 224, and ImageNet normalization. ResNet-50-GN is the timm checkpoint \texttt{resnet50\_gn.a1h\_in1k}, and ViT-B/16 is the timm checkpoint \texttt{vit\_base\_patch16\_224.augreg2\_in21k\_ft\_in1k}. Both use the preprocessing of their checkpoint: bicubic resizing with crop fractions of 0.94 and 0.9, and ImageNet and 0.5/0.5 normalization, respectively.
All predictions are taken in the 200-class Tiny-ImageNet label space of \esd by masking the 1,000-way logits. The TTA losses act on the full logits, as in the official implementations.

\paragraph{TTA configurations.}
Every method takes one gradient step per batch of 64 and updates the affine parameters of the normalization layers. A stream is not reset unless the method resets itself.
TENT~\cite{wang2021tent} uses SGD with momentum 0.9 and a learning rate of $2.5 \times 10^{-4}$ on the ResNets, which is the official ImageNet setting, and $10^{-3}$ on ViT. BatchNorm layers use the statistics of the current batch.
SAR~\cite{niu2023sar} uses the same optimizer and learning rates, a reliable-sample filter at $0.4 \ln C$, a sharpness-aware step with $\rho = 0.05$, and recovery to the source weights when the moving average of the loss falls below 0.2.
SPA~\cite{niu2025spa} uses SGD with momentum 0.9. On ResNet-50-GN the learning rates are $2.5 \times 10^{-3}$ for the normalization parameters and $2.5 \times 10^{-2}$ for its predictor head, with mask and noise ratios of 0.1. On ViT they are $10^{-2}$ and $5 \times 10^{-2}$, with a mask ratio of 0.2 and a noise ratio of 0.4. The low-frequency mask fraction is 0.2, and the noise patches are 16 pixels wide.
We call the pairing of the main grid, TENT on BatchNorm and SPA on GroupNorm and LayerNorm, the \emph{default pairing}.

\paragraph{Corruptions.}
We apply the 15 \inc corruption functions to the 224-pixel capture at severities 3 and 5. The same corruption is applied to every capture of a cell, so the ranking of the settings is affected only through the exposure that the corruption meets. For the stochastic corruptions (the noises, snow, frost, fog, glass blur, motion blur, and elastic deformation), the random realization is drawn independently for every capture and is not shared across the settings of a scene.

\paragraph{Hyperparameters of \ours.}
The search uses $n_1 = 192$, $w = 2$, $\gamma = 6$, and $B = 64$. The optional probe uses $k = 5$, $m = 2$, $z = 1$, and a cap of 16 batches per challenger.
$n_1$ is a multiple of the batch size, so that the commit falls on a batch boundary. In the offline replays that fixed $n_1$, the shortlist contains the TTA-best setting in 81\% of the streams at 100 scenes, 82\% at 200, and 82\% at 500 (84--88\% in the executed runs), so a longer search would not help.
The values were chosen by exact replay of the frozen-model search and of the probe on the recorded captures of l1 and l7 before the end-to-end campaign, and they were not changed afterward.
That campaign ran the method with the probe. We decided to leave the probe out of \ours after the campaign, on the basis of stream accuracy. On l1 and l7 alone the probe lowers stream accuracy on every model (\cref{tab:probe_full}), so the decision does not rest on the other four lightings.
\Cref{tab:perlighting} checks the hyperparameters on the four lightings that were not used for the selection. The gap to the TTA-best setting on l2, l3, l4, and l6 is within 1\pp of the gap on l1 and l7 for every model (2.7 \vs 2.2\pp overall), while the hit rate is lower (52 \vs 71\%). The hit rate follows the lighting and not the selection: l6, which was not used for the selection, has hit rates of 75--86\%, as high as l7, and l2 to l4 have 30--54\%, where \ours more often commits to a setting nearly equivalent to the TTA-best one.
\begin{table}[t]
  \centering\small\setlength{\tabcolsep}{3pt}
  \caption{\textbf{\ours by lighting} (31 conditions, three seeds). The hyperparameters were selected by replay on l1 and l7, and the other four lightings serve as the check. Hit = share of runs that commit to the TTA-best setting (\%). Gap = TTA-best minus \ours (pp), with its selection and residual terms. A residual below zero means that the runs ended above the three-seed mean of the fixed stream of their committed setting.}
  \label{tab:perlighting}
  \fitwidth{\begin{tabular}{ll r cccc}
    \toprule
    Model & Lighting & Runs & Hit & Gap & Selection & Residual \\
    \midrule
    ResNet-18 & l1 & 93 & 60 & 1.89 & 1.69 & 0.20 \\
     & l2 & 93 & 45 & 1.88 & 1.65 & 0.23 \\
     & l3 & 93 & 44 & 1.74 & 1.50 & 0.24 \\
     & l4 & 93 & 44 & 1.81 & 1.59 & 0.21 \\
     & l6 & 93 & 85 & 1.21 & 0.98 & 0.23 \\
     & l7 & 93 & 84 & 1.21 & 1.00 & 0.20 \\
    \midrule
    ResNet-50 & l1 & 93 & 59 & 2.16 & 1.91 & 0.26 \\
     & l2 & 93 & 45 & 2.02 & 1.77 & 0.25 \\
     & l3 & 93 & 45 & 1.91 & 1.64 & 0.27 \\
     & l4 & 93 & 34 & 2.95 & 2.73 & 0.22 \\
     & l6 & 93 & 86 & 1.39 & 1.11 & 0.28 \\
     & l7 & 93 & 83 & 1.75 & 1.50 & 0.25 \\
    \midrule
    ResNet-50-GN & l1 & 93 & 51 & 2.68 & 2.46 & 0.23 \\
     & l2 & 93 & 30 & 3.37 & 3.04 & 0.33 \\
     & l3 & 93 & 31 & 3.58 & 3.37 & 0.21 \\
     & l4 & 93 & 48 & 3.01 & 2.84 & 0.17 \\
     & l6 & 93 & 75 & 2.19 & 2.07 & 0.11 \\
     & l7 & 93 & 81 & 1.88 & 1.82 & 0.06 \\
    \midrule
    ViT-B/16 & l1 & 93 & 67 & 2.07 & 3.02 & $-$0.95 \\
     & l2 & 93 & 45 & 3.95 & 2.92 & 1.03 \\
     & l3 & 93 & 37 & 4.08 & 3.25 & 0.83 \\
     & l4 & 93 & 54 & 4.48 & 4.11 & 0.37 \\
     & l6 & 93 & 83 & 3.26 & 2.89 & 0.37 \\
     & l7 & 93 & 84 & 3.97 & 3.54 & 0.43 \\
    \bottomrule
  \end{tabular}}
\end{table}

\section{Method Details}
\label{supp:method}

\paragraph{Step 1: neighborhood search with the OSUB sampling rule.}
For every setting $a$, the search keeps the number of captures $n_a$ and the sum of their rewards. It also keeps the running mean and variance of the confidence and of the pixel entropy, which give the $z$-scores, and of the reward, which gives the scale of the index.
At scene $t \leq n_1$, the leader $\ell = \argmax_a \bar r_a$ is the visited setting with the highest mean reward, and its leader count $L_\ell$ is incremented. If $L_\ell - 1$ is a multiple of $\gamma + 1 = 7$, the search plays $\ell$. Otherwise it plays an unvisited neighbor of $\ell$ at random if one exists, and else the setting $\argmax_{a \in N(\ell)} \bar r_a + \hat s_r \sqrt{2 \log L_\ell / n_a}$, where $\hat s_r$ is the running standard deviation of the reward.
The neighborhood $N(\ell)$ contains $\ell$ itself and the settings that differ from it by one level of one exposure parameter. We call such a change an \emph{axis move}, whereas a \emph{joint move} may change several parameters at once (\cref{supp:sensitivity}). A setting has at most six such neighbors, and $\gamma = 6$ is this largest degree, as OSUB prescribes. The index is a Gaussian upper confidence bound in place of OSUB's index for Bernoulli rewards, because the reward is a standardized real value.
The search starts at the setting whose mean image luminance over the recorded captures of the lighting is nearest to the mean luminance of the auto-exposed captures. This is a calibration of the camera from image luminance alone, with no labels and no model output. It is computed once per lighting on the recorded captures and is not counted among the exposures of the stream.
The shortlist consists of the $k = 5$ visited settings with the highest $\bar r_a$, in that order, and \ours commits to the first.

\paragraph{Optional probe: leader--challenger comparison.}
The challengers are taken in the order of the shortlist.
Batch $g$, which holds 64 consecutive scenes, is captured at the current challenger if $g \bmod m = m - 1$ and at the leader otherwise.
Each batch at a setting $a$ receives a score, and a higher score is better. On BatchNorm the score is the negative mean prediction entropy after the statistics of every BatchNorm layer are replaced by those of the batch, with the frozen affine parameters and no state carried between batches. The same repaired pass serves the predictions. On ViT the score is the mean of the frozen model's maximum softmax probability, and the frozen predictions are served. GroupNorm uses the same score as ViT, although we do not recommend the probe there.
After each challenger batch, once the challenger and the leader have at least two batches each, the probe computes the pooled standard deviation $s$ of the two sets of batch scores and $\hat\sigma = s\sqrt{1/n_a + 1/n_\ell}$. The challenger is eliminated if $\bar q_a - \bar q_\ell < -z\hat\sigma$, and it replaces the leader if the difference exceeds $z\hat\sigma$. Otherwise the comparison continues. A challenger that reaches the cap of 16 batches is decided by the sign of the difference.
The camera commits when no challenger remains, and $t_c$ is the first image of the next batch. With the default values the probe takes a median of 18 batches, and the commit lands at image 1,344.

\paragraph{Step 2: commit and adaptation.}
A new instance of the TTA method starts at $t_c$ from the frozen parameters, where $t_c = n_1$ without the probe. It is TENT with current-batch statistics on BatchNorm and SPA on GroupNorm and LayerNorm.
The search and the optional probe run without gradients, and no gradient step is taken before $t_c$.

\begin{figure}[t]
  \centering
  \includegraphics[width=\linewidth]{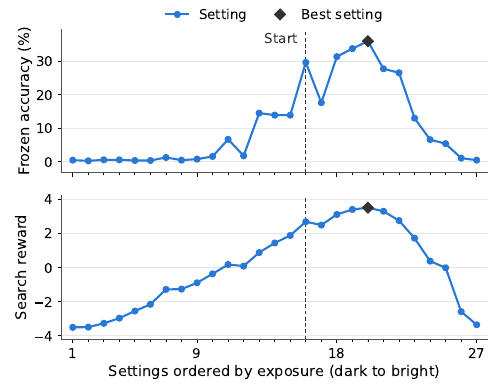}
  \caption{\textbf{The settings of one cell as a search space} (ResNet-50, defocus blur at severity 3, lighting l1). The settings are ordered by exposure. Top: frozen accuracy. Bottom: the search reward computed from all recorded captures. Both rise to a narrow range of good settings and fall again, and accuracy has more local peaks on the way than the reward.}
  \label{fig:structure}
\end{figure}

\paragraph{Structure of the settings.}
\Cref{sec:structure} describes the settings as a search space, and \cref{tab:structure} and \cref{fig:structure} give the details.
These numbers use the recorded captures of all 27 settings in every cell of the main grid, not the executed runs.
The settings are ordered by exposure in stops, $\log_2 \mathrm{ISO} + \log_2 t - 2 \log_2 N$ for shutter time $t$ and f-number $N$. The 27 settings span 17 stops, and this order agrees with the order of the mean image luminance in every lighting (rank correlation above 0.99).
A cell has a \emph{coarse peak} when the mean over nine groups of three consecutive settings rises to one maximum and falls, within a tolerance.
A \emph{local peak} is a setting that no change of one exposure parameter by one level improves and that is below the best setting of the cell by more than the tolerance.
A \emph{climb} starts at the calibrated start setting and moves to the best neighbor until no neighbor is better. It counts as ending at the best setting when it ends within the tolerance of it.
The tolerance is 1\pp for accuracy and 4\% of the cell's range for the other signals.
Frozen accuracy has a coarse peak in every cell, and on average 21 of the 27 settings are below half of the cell's best accuracy.
Along each single parameter, with the other two fixed, accuracy never dips by more than 1\pp at the middle level, so the local peaks come from the interaction of the parameters.
The reward has fewer local peaks than accuracy or confidence, since pixel entropy is the most regular of the signals, and a climb on the reward ends at its best setting more often.

\begin{table}[t]
  \centering\small\setlength{\tabcolsep}{3pt}
  \caption{\textbf{The settings as a search space} (recorded captures of all 27 settings, main grid). Coarse peak = share of cells in which the mean over groups of three settings, ordered by exposure, has one peak (\%). Local peaks = settings per cell that no one-parameter change improves and that are not the best. Top 5 and Best = share of cells in which a climb from the calibrated start ends among the five best settings and within the tolerance of the best one (\%). Pixel entropy and reward: corrupted cells.}
  \label{tab:structure}
  \fitwidth{\begin{tabular}{l cccc}
    \toprule
    Signal & Coarse peak & Local peaks & Top 5 & Best \\
    \midrule
    Frozen accuracy & 100 & 3.8 & 98 & 65 \\
    Confidence & 76 & 2.7 & 98 & 65 \\
    Pixel entropy & 100 & 1.1 & 100 & 97 \\
    Reward & 100 & 1.6 & 100 & 85 \\
    \bottomrule
  \end{tabular}}
\end{table}

\paragraph{Cost of the calibration.}
The start setting is computed once per lighting from the recorded captures of all 1,000 scenes, which a deployed camera does not have.
We therefore recomputed it from $k$ random scenes, using the 27 settings and one auto-exposed shot of each scene (28 captures per scene).
From one scene it equals the start setting of all scenes in 52\% of the draws and lies within one stop of it in 90\%. The share is 68\% from five scenes, 87\% from 20, and 96\% from 50.
A different start is another setting of similar exposure, not a neighbor on the grid.
To measure what this costs, we replayed the search of every stream from the starts that a one-scene calibration gives, weighted by how often each occurs. The shortlist then contains the TTA-best setting in 84\% of the streams, against 87\% with the calibration from all scenes, and the hit rate is 56\% against 58\%.
The stream accuracy by replay (\cref{supp:splice}) is 0.2\pp lower on the streams in which every committed setting has a measured stream (88\% of the streams), and 0.4\pp lower on the corrupted cells of l1 and l7, where all 27 settings were measured. A calibration from the 28 captures of one scene therefore costs a few tenths of a point of stream accuracy.

\section{Census of Ranking Reversals}
\label{supp:census}
In every corrupted cell of the grid, the five settings with the highest frozen accuracy were adapted for ten passes, and in lightings l1 and l7 all 27 settings were. The measured setting with the highest stream accuracy after TTA was then compared with the frozen-best setting. The TTA-best setting of a cell is taken over these settings and every setting that \ours or its probe variant committed to. We also tested the reversals on a held-out seed, in a three-way rotation over the seeds. A setting that is ahead of the frozen-best setting by at least 1\pp on two seeds is ahead on the third in 97\% of cases and by at least 1\pp in 93\%. On BatchNorm these shares are 100 and 97\%, and the held-out margin equals the in-sample one (4.0\pp). On GroupNorm and ViT they are 89 and 81\%, with a held-out margin of 0.9\pp against 4.6\pp in sample.

\begin{figure*}[t]
  \centering
  \includegraphics[width=\linewidth]{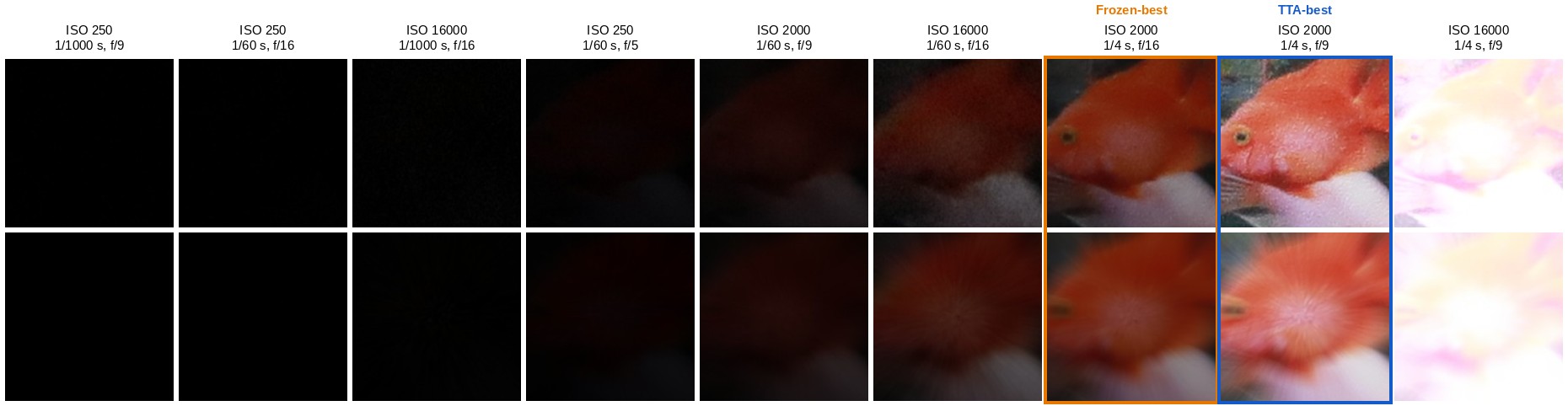}
  \caption{\textbf{One scene at nine of the 27 settings, clean and under zoom blur} (lighting l4; top: clean captures, bottom: zoom blur at severity 5). The settings are ordered by exposure from dark to bright. The frames mark the frozen-best and the TTA-best setting of ResNet-50 in this cell, where the TTA-best setting ends 4.0\pp higher with TENT. It has the wider aperture and is the brighter of the two.}
  \label{fig:settings}
\end{figure*}

\Cref{tab:census} counts the ranking reversals per corruption and model, that is, the cells in which a setting other than the frozen-best one ends at least 1\pp higher after ten passes of TTA in the default pairing. There are 126 in the 720 corrupted cells, 96 of them on the two BatchNorm models. The reversals of 3\pp or more concentrate in zoom blur, pixelate, snow, motion blur, elastic deformation, and contrast. Zoom blur has the most reversals, and \cref{fig:settings} shows one of its cases at severity 5.
The rate is 19\% in the four lightings where five settings were measured and 14\% in the two where all 27 were, so the smaller measured set does not appear to hide reversals.
In the 126 cells with a reversal, \ours ends 2.1\pp above the labeled frozen-best setting with TTA and above it in 82\% of the cells (1.4, 3.4, 0.8, and 0.8\pp on ResNet-18, ResNet-50, ResNet-50-GN, and ViT-B/16). In the other 594 cells it ends 2.7\pp below.
\begin{table*}[t]
  \centering\small
  \caption{\textbf{Census of ranking reversals} (corrupted captures, both severities, six lightings). Each entry is the number of cells in which a setting other than the frozen-best one ends at least 1\pp higher after TTA, out of 12 per model and corruption and out of 48 over the four models. The last column counts the reversals of at least 3\pp. The bottom row sums over the corruptions (180 cells per model, 720 in total).}
  \label{tab:census}
  \fitwidth{\begin{tabular}{l cccc cc}
    \toprule
    Corruption & ResNet-18 & ResNet-50 & ResNet-50-GN & ViT-B/16 & All & $\geq$3\pp \\
    \midrule
    Zoom blur & 9 & 9 & 2 & 2 & 22 & 11 \\
    Pixelate & 0 & 10 & 3 & 1 & 14 & 11 \\
    Elastic deformation & 6 & 5 & 2 & 0 & 13 & 6 \\
    Glass blur & 5 & 5 & 3 & 0 & 13 & 3 \\
    Motion blur & 3 & 7 & 2 & 0 & 12 & 7 \\
    Snow & 7 & 1 & 1 & 0 & 9 & 8 \\
    Gaussian noise & 3 & 2 & 2 & 2 & 9 & 3 \\
    Shot noise & 5 & 3 & 0 & 0 & 8 & 3 \\
    Contrast & 1 & 1 & 1 & 4 & 7 & 4 \\
    Frost & 5 & 1 & 1 & 0 & 7 & 1 \\
    Impulse noise & 0 & 3 & 0 & 2 & 5 & 0 \\
    Defocus blur & 1 & 2 & 0 & 1 & 4 & 0 \\
    JPEG compression & 0 & 1 & 1 & 0 & 2 & 0 \\
    Fog & 1 & 0 & 0 & 0 & 1 & 1 \\
    Brightness & 0 & 0 & 0 & 0 & 0 & 0 \\
    \midrule
    All corruptions & 46 & 50 & 18 & 12 & 126 & 58 \\
    \bottomrule
  \end{tabular}}
\end{table*}

\paragraph{Clean captures.}
Over four models and six lightings there is one case on clean captures. In lighting l2, a setting with lower frozen accuracy ends above the frozen-best setting after TENT, by 2.2\pp on ResNet-18 and 1.7\pp on ResNet-50, and test-time normalization reproduces it (2.1 and 0.8\pp). There is none on GroupNorm or ViT.

\paragraph{Two kinds of ranking reversal.}
On BatchNorm the reversal is a property of the capture. Test-time normalization, which updates no weights, names the same TTA-best setting as TENT in 97\% of cells and finds nearly all of TENT's reversals, and the labeled oracle prefers that setting in almost every large case. One reading is that the favored exposure records more of the scene and that what the frozen model loses on it is removed once the statistics are re-estimated, while the frozen-best setting is classified well by the frozen model but records less of the scene. Frozen accuracy would then penalize a loss that adaptation later removes.
On GroupNorm and LayerNorm it is a property of the method. The methods agree on the TTA-best setting in most cells, but the cells in which they reverse the ranking barely overlap, and the large reversals are failures of one method on one capture: TENT loses 11--15\pp on the frozen-best setting under contrast on ViT, where SPA does not.

\paragraph{The largest BatchNorm case.}
In the case of \cref{fig:case} (ResNet-50, pixelate at severity 5, lighting l1), TENT raises the frozen-best setting (ISO 250, 1/4\,s, f/16) from 18.3 to 26.4\% and the setting with the aperture opened to f/5 from 15.3 to 46.6\%. The labeled oracle reaches 35.6 and 52.3\% at these two settings, so it prefers the same one. Lighting l7 shows the same pattern: the frozen-best setting goes from 17.4 to 32.0\%, and a setting with a higher ISO from 14.6 to 44.7\%.

\section{Sensor Control, Adaptation, and the Oracle Decomposition}
\label{supp:levers}
\Cref{tab:levers} gives, per model, the quantities of \cref{fig:levers} over the whole grid: the gain of TTA under auto-exposure and at the frozen-best setting, and the further gain from re-selecting the setting for the adapted model.
\Cref{tab:split} gives the split of auto-exposure's deficit on clean captures by the labeled normalization-layer oracle, measured against the accuracy on the original images (column Clean). The split has three parts: the part that adaptation could recover, of which ten passes of TTA recover a share, the part that only a better capture recovers, and the part that remains at the best capture even with labels.
The oracle fits the affine parameters of every normalization layer (BatchNorm on current-batch statistics) with true labels in five folds by scene and is evaluated on the held-out fold.
TTA without labels recovers 62--94\% of the adaptable part on the frozen-best setting on the ResNets and ViT (41--43\% on GroupNorm), but only 20--30\% on auto-exposure (66--72\% on ViT).
\begin{table*}[t]
  \centering\small
  \caption{\textbf{Sensor control and adaptation over the main grid} (pp, mean over the 186 cells of each model). TTA at \aepol = gain of TTA on the auto-exposed stream; Sensor = gain of the frozen-best setting over \aepol with the model frozen; TTA at frozen-best = gain of TTA at that same setting; Re-selection = TTA-best\,+\,TTA minus frozen-best\,+\,TTA, the further gain from choosing the setting for the adapted model. TTA $>$ sensor = share of cells where adaptation at \aepol gains more than the frozen-best setting does (\%); Larger at frozen-best = share of cells where TTA gains more at the frozen-best setting than at \aepol (\%).}
  \label{tab:levers}
  \fitwidth{\begin{tabular}{l cccc cc}
    \toprule
    Model & TTA at \aepol & Sensor & TTA at frozen-best & Re-selection & TTA $>$ sensor & Larger at frozen-best \\
    \midrule
    ResNet-18 & $+3.4$ & $+7.3$ & $+8.7$ & $+0.9$ & 23 & 94 \\
    ResNet-50 & $+4.2$ & $+9.0$ & $+9.1$ & $+1.3$ & 24 & 96 \\
    ResNet-50-GN & $+2.5$ & $+15.2$ & $+6.3$ & $+0.3$ & 0 & 83 \\
    ViT-B/16 & $+8.1$ & $+24.1$ & $+12.4$ & $+0.4$ & 3 & 59 \\
    \bottomrule
  \end{tabular}}
\end{table*}

\begin{table*}[t]
  \centering\small
  \caption{\textbf{Decomposition of auto-exposure's deficit} (clean captures, lightings l1 and l7; accuracy and shares in \%). Clean = accuracy on the original images. \aepol\,+\,oracle = accuracy of the labeled oracle on auto-exposed captures. Adaptable and Not adaptable = shares of the deficit that the oracle recovers and does not recover. Efficiency = ten-pass TTA gain divided by the adaptable part, at the frozen-best setting and under auto-exposure.}
  \label{tab:split}
  \fitwidth{\begin{tabular}{lcccccc}
    \toprule
    Model & Clean & \aepol & \aepol\,+\,oracle & Adaptable & Not adaptable & Efficiency, frozen-best / \aepol \\
    \midrule
    ResNet-18 & 82.1 & 13.8 & 32.3 & 27 & 73 & 69 / 25 \\
    ResNet-50 & 86.3 & 17.2 & 35.5 & 26 & 74 & 62--82 / 26 \\
    ResNet-50-GN & 89.9 & 25.5 & 50.2 & 38 & 62 & 41--43 / 30 \\
    ViT-B/16 & 93.2 & 48.4 & 67.8 & 43 & 57 & 82--94 / 69 \\
    \bottomrule
  \end{tabular}}
\end{table*}

\section{Per-Scene Selection with TTA, All Models}
\label{supp:compat}
\Cref{tab:compat_full} gives the clean-capture version of \cref{tab:compat} for the four models. On clean captures, \oracles ends below its frozen accuracy on the two ResNets.

\begin{table*}[t]
  \centering\small
  \caption{\textbf{Capture policies with and without TTA on clean captures, all models} (lightings l1 and l7, ten passes, default pairing, three seeds; accuracy in \%).}
  \label{tab:compat_full}
  \fitwidth{\begin{tabular}{llc cc cc cc cc}
    \toprule
    & & & \multicolumn{2}{c}{ResNet-18} & \multicolumn{2}{c}{ResNet-50} & \multicolumn{2}{c}{ResNet-50-GN} & \multicolumn{2}{c}{ViT-B/16} \\
    Policy & Captures & Labels & Frozen & +TTA & Frozen & +TTA & Frozen & +TTA & Frozen & +TTA \\
    \midrule
    \aepol & 1 & no & 13.8 & 18.4 & 17.2 & 22.0 & 25.5 & 32.8 & 48.4 & 61.7 \\
    Lens & 27 & no & 34.9 & 39.7 & 42.6 & 45.1 & 51.3 & 53.0 & 71.9 & 74.6 \\
    \oracles & 27 & yes & 57.3 & 52.6 & 62.9 & 57.9 & 72.5 & 76.0 & 86.8 & 90.9 \\
    Frozen-best setting & 27 & yes & 35.1 & 46.6 & 42.2 & 51.4 & 54.0 & 59.6 & 75.6 & 81.3 \\
    TTA-best setting & 27 & yes & 35.1 & 46.6 & 42.2 & 51.4 & 54.0 & 59.6 & 75.6 & 81.3 \\
    \ours & 1 & no & 34.1 & 45.9 & 41.7 & 50.6 & 53.5 & 59.1 & 75.6 & 81.1 \\
    \bottomrule
  \end{tabular}}
\end{table*}

\section{Per-Corruption Results}
\label{supp:percorr}
\Cref{tab:main_bycond} splits the results of \cref{tab:main} into clean captures and the two severities, each with the full-stream and late-window gaps to the TTA-best setting.
At severity 3 the gap is about the same on the ResNets and GroupNorm and smaller on ViT (2.4 against 5.1\pp).
\Cref{tab:percorr_sev3,tab:percorr_sev5} give the results per corruption at each severity.
\begin{table*}[t]
  \centering\small
  \caption{\textbf{Main results on \esd by condition} (six lightings, three seeds; accuracy in \%, gaps in pp). The corrupted rows cover 15 corruptions at one severity, 90 cells per model. Full = stream accuracy over 10,000 images including the search; Late = passes 8--10. Frozen-best\,+\,TTA and TTA-best\,+\,TTA hold these two settings, chosen with labels. On l1 and l7, where all 27 settings were measured, the TTA-best setting is the best of the 27 in every cell. Lens takes 27 captures per scene, scored by the frozen model.}
  \label{tab:main_bycond}
  \fitwidth{\begin{tabular}{ll ccc cc cc cc}
    \toprule
    & & & & & \multicolumn{2}{c}{\ours} & \multicolumn{2}{c}{TTA-best\,+\,TTA} & \multicolumn{2}{c}{Gap} \\
    Condition & Model & \aepol\,+\,TTA & Lens\,+\,TTA & Frozen-best\,+\,TTA & Full & Late & Full & Late & Full & Late \\
    \midrule
    Clean & ResNet-18 & 19.6 & 39.7 & 46.6 & 46.2 & 48.7 & 47.0 & 49.2 & 0.73 & 0.47 \\
     & ResNet-50 & 22.4 & 45.4 & 51.1 & 50.6 & 53.9 & 51.4 & 54.6 & 0.86 & 0.71 \\
     & ResNet-50-GN & 33.7 & 53.1 & 59.7 & 59.2 & 61.2 & 59.8 & 61.4 & 0.58 & 0.21 \\
     & ViT-B/16 & 62.5 & 75.2 & 81.4 & 80.9 & 82.3 & 81.4 & 82.6 & 0.52 & 0.31 \\
    \midrule
    Severity 3 & ResNet-18 & 9.9 & 16.1 & 25.7 & 24.7 & 26.6 & 26.4 & 28.1 & 1.69 & 1.57 \\
     & ResNet-50 & 11.2 & 19.4 & 28.8 & 28.0 & 30.8 & 30.2 & 32.9 & 2.15 & 2.11 \\
     & ResNet-50-GN & 15.2 & 29.9 & 37.8 & 35.4 & 37.3 & 38.1 & 40.0 & 2.75 & 2.72 \\
     & ViT-B/16 & 40.8 & 59.9 & 69.2 & 66.8 & 69.6 & 69.2 & 71.6 & 2.39 & 1.99 \\
    \midrule
    Severity 5 & ResNet-18 & 6.7 & 8.9 & 15.1 & 14.5 & 15.5 & 16.1 & 17.0 & 1.61 & 1.57 \\
     & ResNet-50 & 7.4 & 10.3 & 16.8 & 16.1 & 17.6 & 18.1 & 19.6 & 1.99 & 1.96 \\
     & ResNet-50-GN & 7.8 & 15.5 & 22.8 & 20.1 & 21.8 & 23.1 & 24.9 & 2.96 & 3.07 \\
     & ViT-B/16 & 23.6 & 40.8 & 52.7 & 48.3 & 51.5 & 53.4 & 56.7 & 5.09 & 5.24 \\
    \midrule
    All 744 cells & -- & 15.9 & 26.0 & 34.4 & 32.6 & 34.7 & 35.1 & 37.2 & 2.52 & 2.46 \\
    \bottomrule
  \end{tabular}}
\end{table*}

\begin{table*}[t]
  \centering\small
  \caption{\textbf{Per-corruption results at severity 3} (stream accuracy in \%, mean over six lightings, three seeds). Frozen-best and TTA-best = these two settings with TTA, chosen with labels.}
  \label{tab:percorr_sev3}
  {\setlength{\tabcolsep}{3pt}\resizebox{\textwidth}{!}{\begin{tabular}{ll ccccccccccccccc cc}
    \toprule
    Model & Policy & Bright. & Contr. & Defocus & Elastic & Fog & Frost & Gauss. & Glass & Impulse & JPEG & Motion & Pixel. & Shot & Snow & Zoom & Clean & Mean \\
    \midrule
    \multirow{5}{*}{ResNet-18} & \aepol & 18.5 & 9.4 & 14.1 & 11.1 & 4.0 & 2.7 & 5.6 & 12.0 & 5.9 & 11.3 & 12.7 & 20.6 & 6.8 & 3.4 & 9.9 & 19.6 & 9.9 \\
     & Lens & 26.1 & 15.9 & 23.4 & 18.3 & 16.7 & 3.8 & 4.7 & 17.0 & 4.5 & 28.4 & 21.6 & 35.5 & 8.3 & 4.0 & 13.9 & 39.7 & 16.1 \\
     & Frozen-best & 42.4 & 28.7 & 29.8 & 24.7 & 24.6 & 11.3 & 19.3 & 25.0 & 17.1 & 35.8 & 29.2 & 45.4 & 16.5 & 13.8 & 21.3 & 46.6 & 25.7 \\
     & \ours & 40.3 & 28.7 & 29.6 & 25.4 & 23.7 & 7.0 & 17.8 & 25.4 & 16.3 & 34.9 & 29.5 & 44.1 & 15.9 & 9.2 & 23.4 & 46.2 & 24.7 \\
     & TTA-best & 42.4 & 29.2 & 30.0 & 26.1 & 25.3 & 12.2 & 19.3 & 26.4 & 17.1 & 35.8 & 30.4 & 45.4 & 17.4 & 15.0 & 24.5 & 47.0 & 26.4 \\
    \midrule
    \multirow{5}{*}{ResNet-50} & \aepol & 19.4 & 10.7 & 17.7 & 12.3 & 4.6 & 2.4 & 5.8 & 14.6 & 6.4 & 13.5 & 14.2 & 23.1 & 7.6 & 3.5 & 12.4 & 22.4 & 11.2 \\
     & Lens & 32.5 & 24.3 & 29.8 & 19.8 & 22.5 & 3.2 & 9.2 & 21.4 & 8.9 & 29.0 & 26.0 & 37.3 & 10.3 & 0.8 & 16.4 & 45.4 & 19.4 \\
     & Frozen-best & 47.0 & 33.5 & 37.6 & 27.9 & 28.9 & 12.8 & 22.1 & 27.8 & 20.8 & 40.1 & 29.2 & 45.0 & 18.9 & 15.2 & 25.3 & 51.1 & 28.8 \\
     & \ours & 45.1 & 32.4 & 37.0 & 29.1 & 27.2 & 7.4 & 20.0 & 30.4 & 19.7 & 39.6 & 30.7 & 49.5 & 18.2 & 7.5 & 26.6 & 50.6 & 28.0 \\
     & TTA-best & 47.0 & 33.8 & 38.0 & 30.6 & 28.9 & 13.1 & 22.5 & 31.2 & 21.0 & 40.6 & 32.1 & 50.6 & 19.9 & 15.8 & 27.5 & 51.4 & 30.2 \\
    \midrule
    \multirow{5}{*}{ResNet-50-GN} & \aepol & 25.5 & 25.4 & 25.0 & 4.7 & 2.9 & 5.0 & 9.9 & 15.0 & 8.4 & 23.6 & 23.4 & 33.3 & 13.3 & 3.2 & 8.7 & 33.7 & 15.2 \\
     & Lens & 42.4 & 47.2 & 40.4 & 12.2 & 25.0 & 14.6 & 27.3 & 23.8 & 25.6 & 48.7 & 39.5 & 51.9 & 24.7 & 8.9 & 17.0 & 53.1 & 29.9 \\
     & Frozen-best & 54.4 & 50.7 & 47.1 & 19.3 & 31.1 & 24.7 & 32.0 & 34.3 & 33.6 & 51.8 & 45.7 & 57.5 & 33.0 & 22.0 & 29.2 & 59.7 & 37.8 \\
     & \ours & 53.5 & 50.6 & 44.5 & 16.5 & 28.8 & 18.2 & 31.4 & 32.5 & 32.5 & 51.0 & 45.3 & 56.4 & 29.7 & 12.0 & 27.7 & 59.2 & 35.4 \\
     & TTA-best & 54.5 & 51.3 & 47.1 & 20.6 & 31.1 & 24.7 & 33.0 & 35.1 & 33.6 & 51.9 & 45.9 & 57.5 & 33.1 & 22.8 & 29.6 & 59.8 & 38.1 \\
    \midrule
    \multirow{5}{*}{ViT-B/16} & \aepol & 59.0 & 46.6 & 51.4 & 36.7 & 4.0 & 23.3 & 38.7 & 45.9 & 40.8 & 46.7 & 51.2 & 59.9 & 45.4 & 28.6 & 33.8 & 62.5 & 40.8 \\
     & Lens & 68.3 & 70.1 & 65.4 & 51.3 & 48.9 & 41.0 & 62.1 & 60.9 & 65.1 & 69.3 & 67.9 & 74.8 & 61.2 & 42.7 & 50.0 & 75.2 & 59.9 \\
     & Frozen-best & 78.3 & 74.2 & 73.3 & 64.9 & 60.1 & 54.7 & 68.9 & 71.2 & 70.7 & 75.0 & 75.1 & 80.5 & 68.2 & 58.8 & 63.4 & 81.4 & 69.2 \\
     & \ours & 77.6 & 73.9 & 73.0 & 63.1 & 55.6 & 43.5 & 68.4 & 70.0 & 69.6 & 74.1 & 74.5 & 80.1 & 65.9 & 50.9 & 62.3 & 80.9 & 66.8 \\
     & TTA-best & 78.5 & 74.2 & 73.4 & 64.9 & 60.1 & 54.7 & 69.1 & 71.2 & 70.9 & 75.0 & 75.2 & 80.6 & 68.2 & 58.8 & 63.8 & 81.4 & 69.2 \\
    \bottomrule
  \end{tabular}}}
\end{table*}
\begin{table*}[t]
  \centering\small
  \caption{\textbf{Per-corruption results at severity 5} (stream accuracy in \%, mean over six lightings, three seeds). Frozen-best and TTA-best = these two settings with TTA, chosen with labels.}
  \label{tab:percorr_sev5}
  {\setlength{\tabcolsep}{3pt}\resizebox{\textwidth}{!}{\begin{tabular}{ll ccccccccccccccc cc}
    \toprule
    Model & Policy & Bright. & Contr. & Defocus & Elastic & Fog & Frost & Gauss. & Glass & Impulse & JPEG & Motion & Pixel. & Shot & Snow & Zoom & Clean & Mean \\
    \midrule
    \multirow{5}{*}{ResNet-18} & \aepol & 16.5 & 2.7 & 8.0 & 9.1 & 1.9 & 2.0 & 2.3 & 7.8 & 3.0 & 5.8 & 7.5 & 19.0 & 3.4 & 3.4 & 7.4 & 19.6 & 6.7 \\
     & Lens & 18.8 & 1.1 & 9.2 & 14.2 & 6.9 & 2.6 & 2.0 & 9.4 & 0.8 & 7.8 & 11.6 & 29.4 & 4.1 & 4.5 & 10.5 & 39.7 & 8.9 \\
     & Frozen-best & 35.0 & 5.5 & 15.2 & 19.2 & 12.6 & 8.2 & 5.6 & 14.3 & 6.8 & 20.7 & 16.1 & 40.5 & 5.6 & 6.5 & 14.7 & 46.6 & 15.1 \\
     & \ours & 33.6 & 5.0 & 14.8 & 19.8 & 9.3 & 5.7 & 6.6 & 14.9 & 6.5 & 19.1 & 16.1 & 39.3 & 6.2 & 3.1 & 17.1 & 46.2 & 14.5 \\
     & TTA-best & 35.1 & 5.5 & 15.2 & 20.6 & 12.6 & 9.0 & 7.7 & 15.3 & 6.8 & 20.7 & 16.6 & 40.5 & 6.9 & 11.2 & 17.7 & 47.0 & 16.1 \\
    \midrule
    \multirow{5}{*}{ResNet-50} & \aepol & 17.3 & 2.1 & 9.3 & 9.8 & 2.3 & 1.8 & 2.4 & 9.2 & 2.8 & 7.7 & 8.6 & 21.6 & 3.6 & 2.8 & 9.6 & 22.4 & 7.4 \\
     & Lens & 23.4 & 1.3 & 12.5 & 16.4 & 9.2 & 2.2 & 3.5 & 11.8 & 1.3 & 13.6 & 13.7 & 31.1 & 2.7 & 1.1 & 10.9 & 45.4 & 10.3 \\
     & Frozen-best & 40.6 & 6.9 & 18.9 & 22.8 & 15.2 & 8.9 & 6.7 & 17.6 & 6.6 & 23.2 & 14.9 & 35.4 & 6.3 & 10.4 & 17.7 & 51.1 & 16.8 \\
     & \ours & 39.3 & 6.3 & 17.8 & 22.8 & 11.1 & 4.5 & 6.0 & 17.2 & 6.4 & 21.6 & 15.7 & 44.1 & 6.4 & 2.5 & 19.4 & 50.6 & 16.1 \\
     & TTA-best & 40.6 & 6.9 & 19.4 & 23.6 & 15.2 & 8.9 & 7.1 & 18.1 & 7.1 & 23.2 & 17.1 & 45.6 & 7.2 & 10.5 & 20.3 & 51.4 & 18.1 \\
    \midrule
    \multirow{5}{*}{ResNet-50-GN} & \aepol & 23.7 & 8.6 & 11.9 & 2.3 & 0.9 & 2.6 & 1.2 & 4.9 & 1.3 & 10.5 & 12.4 & 25.4 & 3.7 & 1.5 & 5.9 & 33.7 & 7.8 \\
     & Lens & 32.5 & 22.7 & 20.1 & 5.3 & 7.0 & 9.7 & 5.0 & 14.2 & 4.4 & 34.4 & 21.2 & 39.6 & 4.9 & 0.9 & 10.7 & 53.1 & 15.5 \\
     & Frozen-best & 49.1 & 29.3 & 23.4 & 10.4 & 8.3 & 17.6 & 14.1 & 20.0 & 15.1 & 36.1 & 25.1 & 47.6 & 14.4 & 12.6 & 18.4 & 59.7 & 22.8 \\
     & \ours & 47.8 & 26.4 & 22.5 & 8.4 & 5.8 & 11.8 & 11.7 & 18.1 & 12.9 & 34.8 & 24.6 & 48.6 & 10.3 & 1.3 & 16.8 & 59.2 & 20.1 \\
     & TTA-best & 49.1 & 29.3 & 23.4 & 10.4 & 8.3 & 17.9 & 14.2 & 20.4 & 15.1 & 36.4 & 26.0 & 50.0 & 14.4 & 12.6 & 18.6 & 59.8 & 23.1 \\
    \midrule
    \multirow{5}{*}{ViT-B/16} & \aepol & 55.4 & 1.3 & 30.7 & 11.9 & 1.3 & 14.0 & 18.3 & 33.2 & 19.7 & 27.9 & 35.1 & 49.1 & 29.1 & 5.0 & 21.7 & 62.5 & 23.6 \\
     & Lens & 60.6 & 20.4 & 46.6 & 38.3 & 13.6 & 34.4 & 38.0 & 46.6 & 41.1 & 59.7 & 53.8 & 67.0 & 36.5 & 17.2 & 38.1 & 75.2 & 40.8 \\
     & Frozen-best & 74.2 & 29.1 & 55.2 & 51.3 & 22.3 & 48.5 & 48.8 & 58.2 & 52.0 & 64.3 & 62.8 & 75.1 & 49.9 & 49.2 & 50.3 & 81.4 & 52.7 \\
     & \ours & 73.5 & 30.4 & 54.8 & 48.0 & 14.4 & 39.4 & 46.4 & 56.1 & 50.9 & 63.0 & 62.0 & 74.8 & 43.8 & 19.1 & 48.7 & 80.9 & 48.3 \\
     & TTA-best & 74.2 & 37.9 & 55.4 & 51.3 & 22.3 & 48.5 & 49.0 & 58.2 & 52.4 & 64.3 & 62.8 & 75.4 & 49.9 & 49.2 & 50.6 & 81.4 & 53.4 \\
    \bottomrule
  \end{tabular}}}
\end{table*}

\section{Results on a Second Dataset}
\label{supp:es64}
\Cref{tab:es64} repeats the main comparison on the original ImageNet-ES (\cref{sec:results}): 1,000 other scenes under 64 settings and two lightings, clean captures only, with \ours unchanged. On this grid the best settings are within 2\pp of each other, and \ours often commits to one of them other than the TTA-best setting.
\begin{table}[t]
  \centering\small\setlength{\tabcolsep}{3pt}
  \caption{\textbf{Second dataset: the original ImageNet-ES} (64 settings, two lightings, 1,000 other scenes; ten passes, three seeds, default pairing). Stream accuracy (\%). The five settings with the highest frozen accuracy include the TTA-best setting in every cell, and the best settings are within 2\pp of each other, so the gap of \ours stays below 2\pp although it often commits to a setting other than the TTA-best one.}
  \label{tab:es64}
  \fitwidth{\begin{tabular}{llcccccc}
    \toprule
    Model & Lighting & \aepol & Lens & \shortstack{Frozen-\\best} & \ours & \shortstack{TTA-\\best} & Gap \\
    \midrule
    ResNet-18 & l1 & 34.2 & 76.0 & 77.7 & 77.0 & 77.8 & 0.77 \\
    ResNet-18 & l5 & 29.2 & 74.5 & 77.1 & 76.5 & 77.1 & 0.50 \\
    ResNet-50 & l1 & 40.7 & 82.4 & 84.0 & 82.6 & 84.3 & 1.75 \\
    ResNet-50 & l5 & 35.8 & 81.4 & 83.6 & 83.1 & 83.6 & 0.53 \\
    ResNet-50-GN & l1 & 66.4 & 85.9 & 88.4 & 87.9 & 88.4 & 0.46 \\
    ResNet-50-GN & l5 & 63.0 & 85.7 & 87.8 & 87.6 & 87.9 & 0.24 \\
    ViT-B/16 & l1 & 77.6 & 89.8 & 92.2 & 91.9 & 92.2 & 0.32 \\
    ViT-B/16 & l5 & 74.4 & 89.7 & 92.4 & 92.1 & 92.4 & 0.22 \\
    \bottomrule
  \end{tabular}}
\end{table}

\section{Repeated Passes versus Unseen Scenes}
\label{supp:novel}

Real recaptures exist for 1,000 scenes, so a 10,000-image stream revisits each scene ten times.
Three controls and a check of the simulator bound what this changes.

\paragraph{Same adaptation on images seen once (\inc).}
On the official \inc renders of the same label space, we ran the TTA method of each model in the default pairing for 156 steps on two streams: ten passes over the 1,000 scenes (repeated), and one pass over all 10,000 validation images of the 200 classes, each seen once (single pass). We used three seeds and clean images, fog, Gaussian noise, and pixelate at severities 3 and 5.
\Cref{tab:novel} reports the TTA gain per model, averaged over the six corrupted conditions.
On ViT the two streams agree within $\pm 0.7$\pp in all six corrupted cells. On GroupNorm they agree within 2\pp in four of six, and the single-pass stream is ahead by 2.5 and 3.5\pp in the other two. On the two ResNets with TENT they agree within 1.5\pp in all twelve corrupted cells. On clean images TTA does not help in either stream: the gain is within 0.3\pp of zero with SPA and between $-1.0$ and $-1.7$\pp with TENT.
Within the single-pass stream, the gain measured on the 1,000 recaptured scenes alone tracks the gain on all 10,000 (column ``Single pass, same scenes'').

\begin{table}[t]
  \centering\small\setlength{\tabcolsep}{3pt}
  \caption{\textbf{TTA gain after 156 steps: ten passes over 1,000 scenes versus one pass over 10,000 images} (\inc, default pairing, three seeds; mean over fog, Gaussian noise, and pixelate at severities 3 and 5, in pp). Same scenes = the gain on the 1,000 recaptured scenes inside the single-pass stream. The last column is the range of the difference between the two streams over the six conditions.}
  \label{tab:novel}
  \fitwidth{\begin{tabular}{ll ccc c}
    \toprule
    Model & TTA & Repeated & \shortstack{Single\\pass} & \shortstack{Single pass,\\same scenes} & \shortstack{Single pass\\$-$ repeated} \\
    \midrule
    ResNet-18 & TENT & $+23.4$ & $+24.1$ & $+23.2$ & $-1.0$ to $+1.5$ \\
    ResNet-50 & TENT & $+24.5$ & $+24.5$ & $+24.7$ & $-0.8$ to $+0.8$ \\
    ResNet-50-GN & SPA & $+10.4$ & $+11.6$ & $+11.4$ & $-0.5$ to $+3.5$ \\
    ViT-B/16 & SPA & $+3.9$ & $+4.2$ & $+4.5$ & $-0.1$ to $+0.7$ \\
    \bottomrule
  \end{tabular}}
\end{table}

\paragraph{Same setting ranking on unseen scenes.}
Using a recapture simulator fitted to the camera~\cite{kim2026imagenetses}, we rendered 9,000 scenes that are not among the 1,000 under all 27 settings and six lightings, with fog, snow, and frost applied before the simulated capture. We compared the frozen accuracy of the 27 settings on these scenes with the simulator's renders of the 1,000 recaptured scenes under the same conditions. The comparison covers 140 of the 144 cells of four models, three weathers, two severities, and six lightings, because one snow cell at severity 5 lacks a setting in the 1,000-scene renders and is left out on all four models.
The rank correlation of the 27 settings is 0.97 in the median (above 0.90 in 86\% of cells, minimum 0.62). The best setting is the same in 79\% of cells and among the three best settings of the unseen scenes in 99\%, and the mean accuracy over the 27 settings differs by 0.3\pp (within 3\pp in 100\% of cells).
Within the simulator, the setting ranking that \ours searches over is therefore a property of the camera and the lighting, not of the 1,000 scenes.

\paragraph{Fidelity of the simulator.}
We checked the simulator against the real captures on 800 scenes held out from its training, with the same corruption applied after the capture in both.
At severity 5 its ranking of the 27 settings by frozen accuracy agrees with the real one at 0.89--0.95 (Spearman) for brightness, blur, pixelate, JPEG, and elastic deformation. For weather and noise the agreement is 0.56--0.71. There the frozen accuracy is 2--3\% on average, and the real best setting is among the simulator's top three in 21--24 of 24 cells.
The control below uses simulated weather, so we read it as a comparison between policies and not as a measurement of accuracy.
Inside the simulator, weather applied before the capture and weather applied after it rank the settings differently (0.56--0.73 between the two, against 0.90--0.94 for blur). The post-capture weather of our main benchmark therefore only approximates weather in the scene, which is the scope limit stated in \cref{sec:discussion}.

\paragraph{TTA on unseen scenes.}
TTA on real recaptures of unseen scenes cannot be measured, because the recaptures exist for 1,000 scenes only. We therefore ran \ours, Lens\,+\,TTA, and the measured set of fixed settings on the simulated captures of the 9,000 unseen scenes under fog, snow, and frost at severities 3 and 5 (\cref{tab:novel_tta}). The runs use l1 and l7, three seeds, and one pass, so every scene is seen once.
Simulated captures support comparisons between policies, not absolute accuracy.
\ours is above Lens\,+\,TTA in all 48 cells, by 1.6 to 15.0\pp and by 7.9\pp on average (by 7.5--10.7\pp per model and severity on the ResNets and by 5.4--7.3\pp on GroupNorm and ViT). TENT does not decay within the pass: the last 1,000 committed positions are 4--10\pp above the first 1,000 on both ResNets.
Outside fog under l1, the gap to the TTA-best setting is about 1\pp, smaller than on the recaptured ten-pass streams of the same cells.
Fog under l1 is the one simulated regime where the search misses. At both severities and on every model the TTA-best setting is the frozen-best setting, a long exposure that the search does not reach, and the gap is 5--16\pp. Whether real fog under bright light behaves the same cannot be tested without real recaptures of unseen scenes.
\begin{table}[t]
  \centering\small
  \caption{\textbf{TTA on 9,000 unseen scenes} (simulated captures under fog, snow, and frost at severities 3 and 5, lightings l1 and l7, one pass, three seeds; mean over the 12 cells of a model, accuracy in \%). Simulated captures support comparisons between policies, not absolute accuracy. \ours $-$ Lens and its range over the cells are in pp. Gap = TTA-best $-$ \ours (pp). Hit = share of runs that commit to the TTA-best setting (\%).}
  \label{tab:novel_tta}
  {\setlength{\tabcolsep}{3pt}\fitwidth{\begin{tabular}{l cccc cc cc}
    \toprule
    Model & Lens & \shortstack{Frozen-\\best} & \ours & \shortstack{TTA-\\best} & \shortstack{\ours\\$-$ Lens} & Range & Gap & Hit \\
    \midrule
    ResNet-18 & 24.4 & 33.8 & 32.8 & 35.6 & 8.4 & 3.3--12.9 & 2.73 & 61 \\
    ResNet-50 & 28.2 & 39.5 & 38.3 & 41.5 & 10.1 & 1.6--15.0 & 3.18 & 61 \\
    ResNet-50-GN & 40.5 & 49.2 & 47.6 & 49.3 & 7.1 & 1.8--12.4 & 1.71 & 50 \\
    ViT-B/16 & 68.9 & 75.9 & 74.7 & 76.2 & 5.9 & 2.3--9.6 & 1.43 & 69 \\
    \midrule
    All models & 40.5 & 49.6 & 48.4 & 50.6 & 7.9 & 1.6--15.0 & 2.27 & 60 \\
    \bottomrule
  \end{tabular}}}
\end{table}

\section{\ours under Other TTA Methods}
\label{supp:offlabel}
\Cref{tab:offlabel} gives the other pairings summarized in \cref{sec:results}: TENT and SAR on GroupNorm and ViT, the models that the SAR paper evaluates. These runs were measured with the optional confidence probe. Its decisions, like those of the search, use the frozen model only, so the committed setting does not depend on the TTA method and the hit rate stays at 55--76\%. The gap follows the strength of the TTA method and not the pairing. We run only pairings that the papers of these methods evaluate, so SAR is not run on BatchNorm.
\begin{table}[t]
  \centering\small\setlength{\tabcolsep}{3pt}
  \caption{\textbf{\ours under other TTA methods} (62 cells: clean captures and the 30 corrupted variants in l1 and l7; three seeds, ten passes, with the optional confidence probe). Each model runs with a TTA method other than its default one, and the TTA-best setting is taken over the settings measured for that pair. Gap = TTA-best minus \ours (pp). Hit = share of runs that commit to the TTA-best setting (\%). Default = the default pairing (SPA) on the same cells.}
  \label{tab:offlabel}
  \fitwidth{\begin{tabular}{llcccccc}
    \toprule
    Model & TTA & \ours & \shortstack{TTA-\\best} & Gap & \shortstack{Gap,\\default} & Hit & \shortstack{Hit,\\default} \\
    \midrule
    ResNet-50-GN & SAR & 22.9 & 25.5 & 2.62 & 5.08 & 55 & 63 \\
    ResNet-50-GN & TENT & 22.1 & 24.1 & 2.03 & 5.08 & 56 & 63 \\
    ViT-B/16 & SAR & 49.3 & 52.5 & 3.25 & 5.30 & 76 & 82 \\
    ViT-B/16 & TENT & 47.9 & 50.9 & 2.95 & 5.30 & 76 & 82 \\
    \bottomrule
  \end{tabular}}
\end{table}

\section{Gap Decomposition and Failure Modes}
\label{supp:gapfail}
\Cref{tab:gap} splits the gap to the TTA-best setting of \cref{sec:gap} into selection regret and residual, and \cref{tab:fail} lists the three groups of runs with a large gap.
On the full stream the residual is 0.2--0.4\pp, which is the cost of the search. In the late window it is below 0.1\pp, and the selection regret is 1.4--1.8\pp on BatchNorm and 2.6--3.3\pp on GroupNorm and ViT.
Six percent of runs have a gap of 10\pp or more.
In group (a) the search leads with the TTA-best setting in 3--22\% of the snow runs and 19--36\% of the frost runs, and the shortlist contains it in a quarter to a half of the snow runs. In group (b) the frozen model is below 10\% at every one of the 27 settings, SPA reaches 12.5\% on average at the TTA-best setting, and \ours reaches 8.4\%.
Group (c) holds seven runs whose committed setting is the TTA-best one and whose own adaptation collapsed (contrast and fog), while the reference is a mean over three seeds. SPA collapse is wider than that group and belongs to the run. Among the 558 ViT runs of \ours the late-window accuracy is below 5\% in 24, and compared with the replay of the same setting and seed, 7 runs collapse where the replay does not and 8 the other way round.
Excluding the three groups, the gap is 1.4\pp overall (1.0, 1.4, 1.8, and 1.6\pp on the four models), and the selection regret is 1.3\pp.

\begin{table}[t]
  \centering\small\setlength{\tabcolsep}{3pt}
  \caption{\textbf{Gap decomposition per run} (pp; 558 runs per model). Selection = fixed stream of the TTA-best setting minus that of the committed setting; Residual = the committed setting's fixed stream minus the accuracy of \ours, which is the cost of the search images and of the later start of adaptation. The reference and the committed setting's stream are means over the three seeds, so a run's residual also carries the deviation of its own seed.}
  \label{tab:gap}
  \fitwidth{\begin{tabular}{l ccc ccc}
    \toprule
    & \multicolumn{3}{c}{Full stream} & \multicolumn{3}{c}{Late window (passes 8--10)} \\
    Model & Gap & Selection & Residual & Gap & Selection & Residual \\
    \midrule
    ResNet-18 & 1.62 & 1.40 & 0.22 & 1.53 & 1.49 & 0.04 \\
    ResNet-50 & 2.03 & 1.78 & 0.25 & 1.99 & 1.94 & 0.06 \\
    ResNet-50-GN & 2.78 & 2.60 & 0.18 & 2.81 & 2.78 & 0.02 \\
    ViT-B/16 & 3.63 & 3.29 & 0.35 & 3.51 & 3.47 & 0.04 \\
    \bottomrule
  \end{tabular}}
\end{table}

\begin{table}[t]
  \centering\small\setlength{\tabcolsep}{3pt}
  \caption{\textbf{Failure modes} (2,232 runs on the 744 cells, of which 137 have a gap of 10\pp or more). Runs = number of runs in the group, with those of a gap of 10\pp or more in parentheses. Gap = mean gap of the group (pp).}
  \label{tab:fail}
  \fitwidth{\begin{tabular}{@{}l c c p{0.42\linewidth}@{}}
    \toprule
    Group (models) & Runs & Gap & Cause \\
    \midrule
    (a) Frost / snow (all) & 270 (71) & 8.7 & TTA-best setting at the longest exposures, which the reward ranks low \\
    (b) Frozen near zero (GroupNorm) & 105 (13) & 4.1 & Frozen reward cannot rank the settings; \ours 8.4 \vs TTA-best 12.5 \\
    (c) SPA collapse (ViT) & 7 (7) & 29.1 & SPA collapses at the committed setting, which is the TTA-best one \\
    \bottomrule
  \end{tabular}}
\end{table}

\section{Ablations and Sensitivity}
\label{supp:sensitivity}
This section gives the variations summarized in \cref{sec:ablation} with their numbers. \Cref{tab:probe_full} extends \cref{tab:probe}, \cref{tab:probe_score} replays the probe with other scores, and \cref{tab:ablation_full} crosses the search reward with the optional probe on the runs shared by the four variants. In the late window the probe is ahead on ViT, where SPA has converged (\cref{supp:convergence}), so a longer stream would keep this difference.
\begin{table*}[t]
  \centering\small
  \setlength{\tabcolsep}{3pt}
  \caption{\textbf{The optional probe, further measures} (-- = \ours, +p = with the probe). Commit $\geq$3 = share of runs whose committed setting is 3\pp or more below the TTA-best setting in fixed-stream accuracy (\%); $\geq$10 = share of runs whose stream accuracy is 10\pp or more below the TTA-best setting (\%); Hit (reversal) = share of runs that commit to the TTA-best setting in the cells where adaptation changes that setting (\%). Last four columns: stream accuracy with the probe minus without (pp) on the two lightings used to fix the hyperparameters (l1, l7), on the other four, on the 64-setting grid, and on the unseen-scene control.}
  \label{tab:probe_full}
  \fitwidth{\begin{tabular}{l cc cc cc cccc}
    \toprule
    & \multicolumn{2}{c}{Commit $\geq$3} & \multicolumn{2}{c}{$\geq$10} & \multicolumn{2}{c}{Hit (reversal)} & \multicolumn{4}{c}{Accuracy, +p minus --} \\
    \cmidrule(lr){2-3}\cmidrule(lr){4-5}\cmidrule(lr){6-7}\cmidrule(lr){8-11}
    Model & -- & +p & -- & +p & -- & +p & l1, l7 & Other & 64 settings & Unseen \\
    \midrule
    ResNet-18 & 18 & 9 & 1.4 & 1.1 & 45 & 65 & $-0.4$ & $-0.5$ & $-0.9$ & $-1.3$ \\
    ResNet-50 & 22 & 10 & 2.9 & 0.5 & 66 & 74 & $-0.7$ & $-0.7$ & $-0.6$ & $-2.0$ \\
    ResNet-50-GN & 30 & 29 & 8.8 & 16.5 & 57 & 46 & $-2.8$ & $-2.0$ & $-1.0$ & $-4.6$ \\
    ViT-B/16 & 22 & 11 & 11.5 & 11.3 & 58 & 44 & $-2.3$ & $-1.9$ & $-0.5$ & $-3.8$ \\
    \bottomrule
  \end{tabular}}
\end{table*}

\begin{table}[t]
  \centering\small
  \setlength{\tabcolsep}{3pt}
  \caption{\textbf{What the probe scores} (exact replays of the leader--challenger rule with the same shortlist and thresholds; main grid, three seeds). Hit = share of runs that commit to the TTA-best setting (\%), over all runs. Regret (pp) and $\geq$3, the share of runs that commit to a setting 3\pp or more below the TTA-best one (\%), are computed on the runs in which the committed setting of every row has a measured fixed stream. Rev.\ = hit in the cells where adaptation changes the best setting. The repair-entropy row is the measured run.}
  \label{tab:probe_score}
  \fitwidth{\begin{tabular}{l cccc cccc}
    \toprule
    & \multicolumn{4}{c}{ResNet-18} & \multicolumn{4}{c}{ResNet-50} \\
    \cmidrule(lr){2-5}\cmidrule(lr){6-9}
    Probe score & Hit & Regret & $\geq$3 & Rev. & Hit & Regret & $\geq$3 & Rev. \\
    \midrule
    No probe (\ours) & 60 & 1.37 & 19 & 45 & 59 & 1.50 & 18 & 66 \\
    Frozen prediction entropy & 59 & 1.38 & 19 & 57 & 62 & 1.39 & 14 & 64 \\
    Frozen confidence & 59 & 1.39 & 19 & 52 & 63 & 1.39 & 14 & 65 \\
    Repair entropy & 72 & 0.75 & 9 & 65 & 73 & 0.74 & 7 & 74 \\
    \midrule
    & \multicolumn{4}{c}{ResNet-50-GN} & \multicolumn{4}{c}{ViT-B/16} \\
    \cmidrule(lr){2-5}\cmidrule(lr){6-9}
    Probe score & Hit & Regret & $\geq$3 & Rev. & Hit & Regret & $\geq$3 & Rev. \\
    \midrule
    No probe (\ours) & 53 & 2.51 & 29 & 57 & 61 & 3.28 & 22 & 58 \\
    Frozen confidence & 58 & 3.01 & 28 & 46 & 75 & 1.58 & 11 & 44 \\
    Confidence + pixel entropy & 53 & 2.27 & 25 & 57 & 62 & 3.02 & 20 & 61 \\
    \bottomrule
  \end{tabular}}
\end{table}

\begin{table*}[t]
  \centering\small
  \caption{\textbf{Search reward $\times$ optional probe} on the runs shared by the four variants (87\% of the main grid, three seeds). Reward: the frozen model's confidence alone, or with the pixel-entropy term. Acc.\ = stream accuracy, Late = accuracy over passes 8--10 ($\dagger$: replayed variant, \cref{supp:splice}); Hit = share of runs that commit to the TTA-best setting (\%); Regret = fixed-stream accuracy of the TTA-best setting minus that of the committed setting (pp); Search loss = frozen accuracy lost in the search images relative to the frozen-best setting (pp). On GroupNorm and LayerNorm the probe scores the frozen confidence.}
  \label{tab:ablation_full}
  \fitwidth{\begin{tabular}{ll ccccc ccccc}
    \toprule
    & & \multicolumn{5}{c}{BatchNorm (TENT)} & \multicolumn{5}{c}{GroupNorm / LayerNorm (SPA)} \\
    Reward & Step & Acc. & Late & Hit & Regret & Search loss & Acc. & Late & Hit & Regret & Search loss \\
    \midrule
    Confidence & -- & 21.68$^\dagger$ & 23.63$^\dagger$ & 44 & 3.16 & 4.08 & 44.51$^\dagger$ & 47.01$^\dagger$ & 48 & 4.14 & 9.03 \\
    Confidence & Probe & 21.99 & 24.85 & 66 & 1.37 & 4.08 & 43.63$^\dagger$ & 48.45$^\dagger$ & 65 & 2.23 & 9.03 \\
    \textbf{+ pixel entropy} & \textbf{-- (\ours)} & 23.37 & 25.36 & 62 & 1.47 & 1.94 & 46.01 & 48.40 & 60 & 2.74 & 4.65 \\
    + pixel entropy & Probe & 22.70 & 25.60 & 74 & 0.75 & 1.94 & 43.92 & 48.69 & 70 & 2.02 & 4.65 \\
    \bottomrule
  \end{tabular}}
\end{table*}

\begin{table*}[t]
  \centering\small
  \setlength{\tabcolsep}{3pt}
  \caption{\textbf{Two controls for \ours.} Left: holding the luminance-calibrated start setting from the first scene, with TTA, against \ours, which searches from that setting (l1 and l7, where the start setting has a measured stream in every cell; all conditions, three seeds; stream accuracy \%). Right: the frozen model on the captures \ours takes, \ours itself, and the resulting TTA gain, against the TTA gain on the auto-exposed stream (all cells of the main grid; pp).}
  \label{tab:controls}
  \fitwidth{\begin{tabular}{l ccc cccc}
    \toprule
    & \multicolumn{3}{c}{Search \vs holding the start} & \multicolumn{4}{c}{TTA gain on the selected stream} \\
    \cmidrule(lr){2-4}\cmidrule(lr){5-8}
    Model & Start\,+\,TTA & \ours & Diff. & Frozen & \ours & Gain & Gain at \aepol \\
    \midrule
    ResNet-18 & 15.9 & 20.7 & $+4.8$ & 11.6 & 20.5 & $+8.9$ & $+3.4$ \\
    ResNet-50 & 18.1 & 23.3 & $+5.2$ & 13.2 & 23.0 & $+9.8$ & $+4.2$ \\
    ResNet-50-GN & 24.0 & 29.2 & $+5.2$ & 22.8 & 28.7 & $+6.0$ & $+2.5$ \\
    ViT-B/16 & 49.9 & 59.2 & $+9.3$ & 46.9 & 58.3 & $+11.4$ & $+8.1$ \\
    \bottomrule
  \end{tabular}}
\end{table*}

\paragraph{Controls.}
\Cref{tab:controls} asks whether the search is needed once the luminance calibration is available, and whether the unlabeled policy selects streams on which adaptation helps.
Holding the calibrated start setting from the first scene, with TTA, ends 4.8 to 9.3\pp below \ours on the two lightings where the start setting has a measured stream in every cell, and the search leads with the start setting in under 5\% of runs.
The frozen model on the captures that \ours takes is 6.0 to 11.4\pp below \ours. This TTA gain is larger than the gain on the auto-exposed stream (2.5 to 8.1\pp) on every model.

\paragraph{Image term.}
Replacing pixel entropy by other image statistics in the reward lowers the shortlist's recall of the TTA-best setting (pixel entropy 86\%, edge and gradient statistics 73--78\%), and edge and gradient statistics collapse under impulse noise and snow because noise adds edges.
Clipped fraction, sharpness, RMS contrast, and dynamic range, added to confidence, do not rank the TTA-best setting first more often than confidence alone (64--66\% \vs 67\%).

\paragraph{Probe score.}
In an offline ranking of all 27 settings of a BatchNorm cell on one-pass test-time-normalization streams, the repair entropy picks the TTA-best setting in 78\% of cells (regret 0.45\pp). The frozen model's prediction entropy picks it in 69\%, labeled frozen accuracy in 68\%, and the distance of the batch statistics from the source in 36--65\%, so the most source-like setting is not the TTA-best one.
In the BatchNorm cells with a ranking reversal, the batch means of the TTA-best setting are nevertheless closer to the source means than those of the frozen-best setting in the early layers: in the stem the mean shift is 0.23 against 0.46 source standard deviations on ResNet-18 and 0.13 against 0.30 on ResNet-50, smaller in 87 and 84\% of the cells. The difference shrinks with depth and is gone in the last stage, where the TTA-best setting is slightly farther from the source in 54 and 72\% of the cells.
Repair \emph{accuracy}, which needs labels, reaches 89--94\%, so the difference is the cost of working without labels.
These rankings use all recorded captures. The probe rows of \cref{tab:confent} rank the measured settings of a cell by their mean score, and \cref{tab:probe_score} ranks the shortlist under the leader--challenger rule. They use other candidate sets and budgets, so their levels are not comparable with these.
\Cref{tab:probe_score} isolates the score at the probe's own budget. With the same shortlist, batches, and thresholds, a probe scored by the frozen model's prediction entropy or confidence leaves the regret of the ResNets where it is without a probe, and the repair entropy halves it. Its advantage is mostly outside the cells where adaptation changes the best setting.
On ViT the frozen confidence is as good as labeled frozen accuracy (85 \vs 89\%), and on GroupNorm nothing label-free reaches it (56--61 \vs 83\%).
Over all 27 settings, the most confident setting is the frozen-best one in 90\% of the ViT cells and in 60\% of the GroupNorm cells. When the confidence probe changes the committed setting, the new setting has higher frozen accuracy in 82\% of the changes on ViT and in half of them on GroupNorm. There the damage is concentrated in noise and elastic deformation, and the probe moves to settings of lower pixel entropy.
Scoring the probe by the search reward (confidence plus pixel entropy) repairs the GroupNorm commit, but stream accuracy stays below \ours, and on ViT it removes the probe's gain.

\paragraph{Move set and budget.}
Axis moves and joint moves reach the same shortlist recall at 200 scenes (82 \vs 82\%, and 83 \vs 84\% on BatchNorm), and axis moves lose half as much accuracy while searching (4.1 \vs 8.3\pp of the search images).
Exposure-aware moves that change two parameters at constant exposure value, tested on the BatchNorm models, reach a slightly higher recall (86\% against 83\% for axis and 84\% for joint moves) at a search loss between the two (3.4 against 2.2 and 4.4\pp) and a larger neighborhood.
Recall saturates with the length of the search: 81\% at 100 scenes, 82\% at 200, 82\% at 500.

\paragraph{Sensitivity.}
\Cref{tab:sensitivity} was measured end to end with the optional probe, every variant against the default values on the same 66 cells per model (seed 0, ten passes). $n_1$ and $w$ belong to the search, and $m$, $z$, and the cap belong to the probe. The table gives the change in stream accuracy, and the effects on the hit rate and on the commit position are stated below.
The probe threshold $z \in \{0.5, 1, 2\}$, the cap $\in \{8, 16, 32\}$, and the reward weight $w \in \{1, 2, 4\}$ each change ten-pass accuracy by less than 1\pp on every model. The hit rate moves by at most 3 points for the thresholds and the cap and by up to 6 points for $w = 1$ on the ResNets.
The cap does not move the median commit position, and a stricter threshold ($z = 2$) delays it by 5--21\%.
The two hyperparameters that matter trade search time against accuracy. Probing the challenger every fourth batch ($m = 4$) commits 84--95\% later and costs 0.6--3.4\pp, and a longer search ($n_1 = 384$) raises the hit rate on BatchNorm by 3--7 points but costs 0.4--1.6\pp of stream accuracy, because more scenes are served without adaptation.
\begin{table}[t]
  \centering\small
  \caption{\textbf{Sensitivity to the hyperparameters} (measured end to end with the optional probe on 66 cells per model: clean captures in six lightings and the 30 corrupted variants in l1 and l7; seed 0, ten passes). Change in stream accuracy (pp) of each variant against the default values ($n_1 = 192$, $w = 2$, $m = 2$, $z = 1$, cap 16) on the same cells.}
  \label{tab:sensitivity}
  \fitwidth{\begin{tabular}{l cccc}
    \toprule
    Variant & ResNet-18 & ResNet-50 & ResNet-50-GN & ViT-B/16 \\
    \midrule
    $n_1 = 128$ & $-0.31$ & $-0.25$ & $-0.26$ & $-0.50$ \\
    $n_1 = 384$ & $-0.44$ & $-0.66$ & $-0.44$ & $-1.64$ \\
    $w = 1$ & $-0.53$ & $-0.62$ & $-0.16$ & $+0.08$ \\
    $w = 4$ & $+0.01$ & $-0.01$ & $-0.14$ & $-0.41$ \\
    $m = 4$ & $-0.55$ & $-0.91$ & $-1.11$ & $-3.40$ \\
    $z = 0.5$ & $+0.01$ & $+0.11$ & $-0.03$ & $+0.07$ \\
    $z = 2$ & $-0.21$ & $-0.38$ & $-0.75$ & $-0.95$ \\
    cap $= 8$ & $+0.01$ & $+0.07$ & $+0.08$ & $-0.83$ \\
    cap $= 32$ & $-0.00$ & $-0.07$ & $-0.35$ & $-0.93$ \\
    \bottomrule
  \end{tabular}}
\end{table}

\section{Confidence versus Prediction Entropy}
\label{supp:confent}
\ours scores the frozen model by its confidence (maximum softmax probability) in the search reward. The optional probe scores the frozen confidence on ViT and the prediction entropy of the repaired model on BatchNorm.
\Cref{tab:confent} shows that the two measures are interchangeable for the frozen model. As the model's term of the search reward, they give nearly the same recall, hit rate, and search loss, they shortlist the same settings in 87\% of the slots, and they pick the same leader in 84\% of streams. As the probe score, they pick the TTA-best setting about equally often, within 4 points on every model, and their rankings of a cell's settings correlate at 0.95--0.98 (Spearman).
\begin{table}[t]
  \centering\small\setlength{\tabcolsep}{3pt}
  \caption{\textbf{Confidence versus prediction entropy as the model's term} (exact replays on the recorded captures of the main grid, three seeds). Search: Step~1 with reward $z(\text{score}) + 2\,z(\text{pixel entropy})$; recall = TTA-best setting in the shortlist, hit = shortlist leader is the TTA-best setting, loss = frozen accuracy lost over the 192 search captures (pp). Probe: the measured setting of a cell with the best mean frozen score; hit = it is the TTA-best setting, regret = accuracy of the TTA-best setting minus that of the chosen setting (pp).}
  \label{tab:confent}
  \fitwidth{\begin{tabular}{ll cccc}
    \toprule
    Measure & Score & ResNet-18 & ResNet-50 & \shortstack{ResNet-\\50-GN} & ViT-B/16 \\
    \midrule
    Search: recall (\%) & Confidence & 88 & 86 & 84 & 88 \\
     & Pred. entropy & 88 & 84 & 84 & 89 \\
    Search: hit (\%) & Confidence & 60 & 59 & 53 & 61 \\
     & Pred. entropy & 59 & 60 & 53 & 59 \\
    Search: loss (pp) & Confidence & 1.4 & 2.4 & 3.8 & 5.5 \\
     & Pred. entropy & 1.4 & 2.4 & 3.7 & 5.6 \\
    \midrule
    Probe: hit (\%) & Confidence & 62 & 58 & 57 & 85 \\
     & Pred. entropy & 58 & 59 & 55 & 83 \\
    Probe: regret (pp) & Confidence & 1.35 & 2.07 & 3.08 & 0.42 \\
     & Pred. entropy & 1.47 & 1.90 & 3.02 & 0.53 \\
    \bottomrule
  \end{tabular}}
\end{table}

\section{Convergence of Adaptation over Ten Passes}
\label{supp:convergence}

\begin{figure*}[t]
  \centering
  \includegraphics[width=\linewidth]{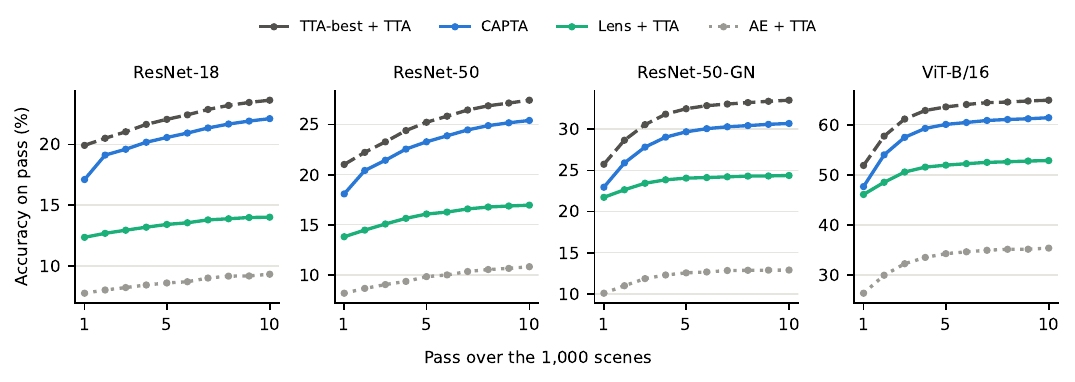}
  \caption{\textbf{Accuracy by pass} on the 744 cells of the main grid (three seeds): TTA-best\,+\,TTA, \ours, Lens\,+\,TTA and \aepol\,+\,TTA. \ours is below the reference stream in the first pass, which holds its search, and then runs parallel to it.}
  \label{fig:passes}
\end{figure*}

Batch-agnostic layers gain little in one pass and most of their gain between passes 2 and 6: on GroupNorm and ViT the ten-pass gain of SPA exceeds the one-pass gain by 4.5--5.8\pp on a good setting and by 5.8--11\pp on auto-exposure (\cref{fig:passes}).
Whether ten passes reach the steady state depends on the normalization layer. We fit a saturating curve $a - b\,e^{-k/\tau}$ to the seed-mean per-pass accuracy of every fixed-setting stream of the grid in the default pairing (9,127 cell--setting curves) and measure the prediction churn between consecutive passes on the same scenes.
SPA on GroupNorm and ViT converges. The time constant is $\tau = 1.3$--2.0 passes, the remaining gain to the asymptote is 0.0--0.1\pp (79--95\% of curves within 0.5\pp), 85--94\% of the ten-pass gain is reached by pass 5, and churn falls from 26--31\% of scenes between passes 1 and 2 to 4.5--9\% between passes 9 and 10.
TENT on the ResNets does not converge. Accuracy still rises by +0.11 to +0.32\pp per pass over passes 6--10, three to five times the sampling error of a pass, and the fits are near-linear ($\tau = 5$--10 passes, 55--68\% of the gain by pass 5). Another 0.6--2.6\pp is predicted by pass 50, the gradient norm does not decay, and the prediction entropy keeps falling. The gain of TENT does not depend on seeing the scenes again: on \inc it is the same on 10,000 images that are seen once (\cref{supp:novel}).
The ranking, however, is settled. The setting that is best over ten passes is also the best on passes 8--10 in 93--98\% of cells and on pass 10 alone in 91--97\%, with a regret of at most 0.05\pp where it is not. The ranking that \ours must find is therefore settled even though the level is not.

\section{Replaying a Run from Its Commit}
\label{supp:splice}

Because every setting a policy commits to has a recorded fixed-setting TTA stream for every seed, the full-stream accuracy of a run that commits at image $t_c$ to setting $a_c$ can be replayed as
$\hat A = [\,t_c \cdot A_{\text{search}} + (T - t_c)\cdot \bar A_{a_c}(1{:}T - t_c)\,]/T$,
where $A_{\text{search}}$ is the accuracy of the $t_c$ images before the commit and $\bar A_{a_c}(1{:}n)$ the accuracy of the committed setting's fixed stream over its first $n$ images.
A replayed run differs from an executed one only in that the TTA method meets the scenes in a shifted order.
We checked it against both executed policies.
On the 2,232 runs of \ours, the mean difference between the executed run and its replay is $-0.01$, $+0.01$, $-0.02$, and $+0.03$\pp on ResNet-18, ResNet-50, ResNet-50-GN, and ViT, and the mean absolute difference is 0.08, 0.09, 0.64, and 1.74\pp. The grid means agree to two decimals, and the executed run commits to the replayed setting in every case.
On the 2,232 runs with the probe the mean difference is $+0.02$\pp, and the mean absolute difference is 0.14, 0.16, 0.46, and 1.77\pp.
The larger absolute differences on ViT are SPA collapses, which depend on the first batches a run sees: the executed run collapses where the replay does not in 7 runs, and the reverse happens in 8.
On the 168 runs of the 64-setting grid and the unseen-scene control no executed run differs from its replay by more than 0.9\pp.
The replay is used for the variants of the reward ablation that \cref{tab:ablation_full} marks as replayed, for the probe scores of \cref{tab:probe_score}, and for the calibration study of \cref{supp:method}. It is not used for any other number of \ours.

\end{document}